\documentclass[lettersize,journal]{IEEEtran}
\usepackage{amsmath,amsfonts}
\usepackage{algorithmic}
\usepackage{algorithm}
\usepackage{array}
\usepackage[caption=false,font=normalsize,labelfont=sf,textfont=sf]{subfig}
\usepackage{textcomp}
\usepackage{stfloats}
\usepackage{url}
\usepackage{verbatim}
\usepackage{graphicx}
\usepackage{cite}
\usepackage{xcolor}
\usepackage{tabularx}
\usepackage{array}

\usepackage{soul}
\sethlcolor{yellow}

\usepackage{multirow}
\graphicspath{{figures/}}

\begin{document}

\title{Stereo Visual Navigation for Global Displacement Prediction of Autonomous Vehicles in GNSS-Compromised Environments}



\author{
Ahmad~Mohammadi,~\IEEEmembership{Graduate Student Member,~IEEE,}
Vahid~Hemmati,
Parham~Kebria,~\IEEEmembership{Senior Member,~IEEE,}
Frederick~Owusu-Ambrose,
Ali~Karimoddini,~\IEEEmembership{Senior Member,~IEEE,}
Abdollah~Homaifar,~\IEEEmembership{Senior Member,~IEEE,}
and~Edward~Tunstel,~\IEEEmembership{Fellow,~IEEE}%
\thanks{A. Mohammadi, P. Kebria, F. Owusu-Ambrose,
A. Karimoddini, and A. Homaifar are with the Department of Electrical
and Computer Engineering, North Carolina A\&T State University,
Greensboro, NC, USA.}%
\thanks{V. Hemmati is with the Department of Robotics \& Artificial Intelligence, Edmonds College, Lynnwood, WA, USA.}%
\thanks{E. Tunstel is with Southwest Research Institute,
San Antonio, Texas, USA.}%
\thanks{Corresponding author: Abdollah Homaifar
(e-mail: homaifar@ncat.edu).}%
\thanks{This work has been submitted to the IEEE for possible publication. Copyright may be transferred without notice, after which this version may no longer be accessible.}
}



\maketitle

\begin{abstract}
Reliable vehicle localization remains challenging in Global Navigation Satellite System (GNSS)-compromised and GNSS-denied environments where satellite positioning may become unavailable, degraded, or vulnerable to interference and spoofing. This paper presents a stereo visual navigation framework for short-horizon planar global displacement prediction of autonomous vehicles. Stereo point correspondences are established using the Scale Invariant Feature Transform (SIFT), and temporal correspondences are tracked using a chained Kanade--Lucas--Tomasi (KLT) tracker. The resulting correspondences form a compact 101 geometric feature representation. A conditional framework classifies displacement direction independently for the global longitudinal and lateral displacement components ($dx_g$ and $dy_g$, respectively) using XGBoost classifiers, followed by specialized XGBoost prediction models. Evaluation uses a custom differential-drive vehicle equipped with a synchronized 60 mm baseline global-shutter stereo camera system in an indoor miniature city environment with VICON motion capturing ground truth. The proposed classifiers achieved test accuracies of 88.5\% and 88.0\% for $dx_g$ and $dy_g$, respectively. The displacement prediction framework achieved three-standard-deviation displacement error of 19.54 mm and 19.86 mm for $dx_g$ and $dy_g$. At the trajectory level, the reconstructed visual trajectory achieved an ATE RMSE of 210.92 mm and a translational RPE RMSE of 7.12 mm. The complete framework required approximately 216.8 ms per displacement estimate, corresponding to 4.6 updates per second. These results demonstrate the effectiveness of compact geometric features for short-horizon planar displacement prediction in GNSS-compromised and GNSS-denied environments.
\end{abstract}


\section{Introduction}\label{sec:introduction}
Accurate vehicle localization and motion awareness are essential components of autonomous vehicles (AVs), supporting trajectory planning, obstacle avoidance, motion control, and safe navigation. Many AV platforms rely heavily on the Global Navigation Satellite System (GNSS) to estimate vehicle position, navigation and time (PNT). However, GNSS measurements can become unreliable in urban canyons, tunnels, dense infrastructure environments, or signal degraded regions due to multipath propagation, signal blockage, interference, or intentional signal manipulation such as GNSS spoofing attacks \cite{psiaki2016gnss, humphreys2008gnss, mohammadi2025timeseries, ahmadsmc2025, owusuambrose2026onset}. Consequently, complementary onboard navigation approaches capable of operating independently of GNSS signals have received significant research attention \cite{scaramuzza2011visual,fraundorfer2012visual,Agostinho,cheng2022review}.

Vision based navigation has emerged as an effective complementary solution because cameras provide rich environmental information while maintaining relatively low hardware cost and wide availability on modern AVs \cite{scaramuzza2011visual, fraundorfer2012visual, Agostinho, cheng2022review}. In particular, stereo camera systems allow direct depth estimation through disparity measurements, enabling metric scale recovery without the scale ambiguity commonly associated with monocular vision systems \cite{scaramuzza2011visual, Agostinho}. Stereo visual navigation methods have therefore been investigated extensively for vehicle localization, motion estimation, and navigation applications.

Many existing visual navigation and visual odometry frameworks rely on computationally intensive optimization pipelines, dense image processing, simultaneous localization and mapping formulations, or deep neural network architectures requiring high performance computational hardware \cite{campos2021orbslam3, teed2021droidslam, wang2021tartanvo}. Although these approaches can provide highly accurate localization, their computational complexity may limit practical deployment on lightweight AV platforms and resource constrained edge devices. In addition, many deep sequence learning approaches rely on recurrent temporal architectures that require long sequential histories.

Feature based visual navigation methods continue to provide attractive alternatives due to their geometric interpretability and reduced computational requirements compared with dense image processing approaches. Distinctive image features can be extracted using methods such as the Scale Invariant Feature Transform (SIFT) \cite{lowe2004distinctive}, while temporal feature correspondences can be maintained using tracking approaches such as the Kanade--Lucas--Tomasi tracker (KLT) \cite{lucas1981iterative,tomasi1991klt}. These methods provide stable visual correspondences that can be transformed into compact geometric representations suitable for motion estimation and navigation tasks.


In this study, a stereo visual navigation framework is presented for planar global displacement prediction of AVs operating in GNSS compromised and denied environments. Instead of estimating full vehicle trajectories directly through computationally intensive optimization frameworks, the proposed method focuses on predicting short horizon planar global displacement between synchronized image frames. A conditional prediction architecture is introduced in which displacement direction is first classified and then processed using specialized prediction models for positive and negative motion directions. Stereo feature correspondences and temporal tracking measurements are transformed into compact engineered geometric feature representations suitable for machine learning based displacement prediction. The resulting framework emphasizes computational simplicity, geometric interpretability, and a modular design that allows individual processing stages to be analyzed and optimized independently, while focusing on compact geometric feature representations and lightweight prediction models.

The remainder of this paper is organized as follows. The contributions of this study are summarized in Section~\ref{sec:contributions}. Related research in visual navigation and displacement prediction is reviewed in Section~\ref{sec:related_work}. The proposed methodology is presented in Section~\ref{sec:methodology}. The experimental platform, data collection procedures, and dataset preparation are described in Section~\ref{sec:experimental_platform}. Experimental evaluation results, and discussion are presented in Section~\ref{sec:results}. Finally, conclusions and future research directions are presented in Section~\ref{sec:conclusion}.

\section{Contributions of This Study}\label{sec:contributions}

The contributions of this work are summarized as follows:
\begin{itemize}
\item A stereo feature based visual navigation framework is developed for planar global displacement prediction of AVs operating in GNSS compromised and denied environments. The proposed formulation utilizes stereo feature correspondences and temporal tracking measurements to generate geometrically interpretable representations for displacement prediction.
\item A short horizon planar global displacement prediction strategy is introduced in which displacements between time steps are predicted directly instead of estimating absolute vehicle position. This formulation reduces dependence on long temporal histories and avoids the need for recurrent neural network architectures.
\item A conditional displacement prediction framework is introduced in which displacement direction is first classified and subsequently processed using specialized XGBoost prediction models for positive and negative displacements. This decomposition simplifies the prediction task, uses a compact engineered geometric feature representation, and reduces dependence on computationally intensive deep learning architectures.
\end{itemize}

The proposed framework is organized as a modular pipeline that separates stereo feature extraction, temporal tracking, geometric feature construction, motion direction classification, and displacement prediction. This structure allows each processing stage to be analyzed and optimized independently.

\section{Related Work}\label{sec:related_work}

Vision based navigation has been widely studied as a complementary localization approach for mobile robots and AVs. Classical visual odometry (VO) estimates camera motion from image sequences by detecting, matching, and tracking visual information across frames \cite{Agostinho,cheng2022review}. Stereo vision is particularly useful because metric depth can be recovered from disparity, allowing scale to be estimated directly without monocular scale ambiguity \cite{Agostinho}. These properties make visual navigation an important alternative when GNSS is unavailable or compromised by spoofing attacks \cite{ahmadsmc2025,mohammadi2025gpsifsa}.

Feature based methods remain important because they use distinctive image points rather than full image representations. SIFT provides repeatable keypoints and descriptors under changes in scale, rotation, and viewpoint \cite{lowe2004distinctive}, while the KLT tracker provides temporal correspondence using local intensity gradients and iterative image registration \cite{lucas1981iterative}. Learned local feature and matching methods improve correspondence estimation. SuperPoint learns interest point detection and description \cite{detone2018superpoint}, R2D2 learns repeatable and reliable keypoints and descriptors \cite{revaud2019r2d2}, and SuperGlue formulates feature matching as a graph neural network based assignment problem \cite{sarlin2020superglue}. These methods can improve matching robustness but introduce additional model dependencies and computational complexity.

Optimization based VO, visual-inertial odometry (VIO), and simultaneous localization and mapping (SLAM) systems have achieved strong performance for full pose estimation and mapping. Oriented FAST and Rotated BRIEF based SLAM systems, including ORB-SLAM2 and ORB-SLAM3, support monocular, stereo, RGB-D, and visual-inertial configurations with relocalization, loop closing, and map reuse \cite{murartal2017orbslam2,campos2021orbslam3}. Direct Sparse Odometry (DSO) and Stereo DSO estimate motion through photometric optimization in monocular and stereo settings \cite{engel2018dso,wang2017stereodso}. Visual-inertial navigation systems such as VINS-Mono, VINS-Fusion, and VI-DSO couple visual measurements with inertial measurement unit (IMU) data through nonlinear optimization, pose graph formulation, or direct photometric optimization \cite{qin2018vinsmono,qin2019vinsfusion,vonstumberg2018vidso}. Benchmark studies show that VIO performance depends strongly on algorithm design, sensor configuration, trajectory type, and computing platform \cite{delmerico2018benchmark}. These methods are powerful, but commonly require nonlinear optimization, keyframe management, loop closure, inertial state estimation, or photometric calibration.

Deep learning based VO and SLAM methods improve motion estimation and reduce manual feature design. Deep Visual Odometry (DeepVO) uses recurrent convolutional neural networks (CNNs) for sequence based motion inference \cite{wang2017deepvo}. Other methods combine depth, pose, optical flow, uncertainty, or geometric pose estimation. These include Unsupervised Deep Visual Odometry (UnDeepVO), Deep Virtual Stereo Odometry (DVSO), Deep Video-to-Depth (DeepV2D), Deep Depth, Deep Pose, and Deep Uncertainty for Visual Odometry (D3VO), Tartan Visual Odometry (TartanVO), and Depth and Flow for Visual Odometry (DF-VO) \cite{li2018undeepvo,yang2018dvso,teed2020deepv2d,yang2020d3vo,wang2021tartanvo,zhan2021dfvo}. Recent systems, including Deep Recurrent Optimization for Visual Simultaneous Localization and Mapping (DROID-SLAM) and Deep Patch Visual Odometry (DPVO), improve pose and depth estimation through recurrent optimization and learned patch tracking \cite{teed2021droidslam,teed2023dpvo}. Recurrent All Pairs Field Transforms Stereo (RAFT-Stereo) improves stereo disparity estimation using recurrent field transforms \cite{lipson2021raft}. These studies establish stereo vision as a practical basis for GNSS-independent vehicle motion estimation, motivating the stereo displacement prediction framework developed in this work.

\begin{figure*}[t]
\centering
\includegraphics[width=0.99\textwidth]{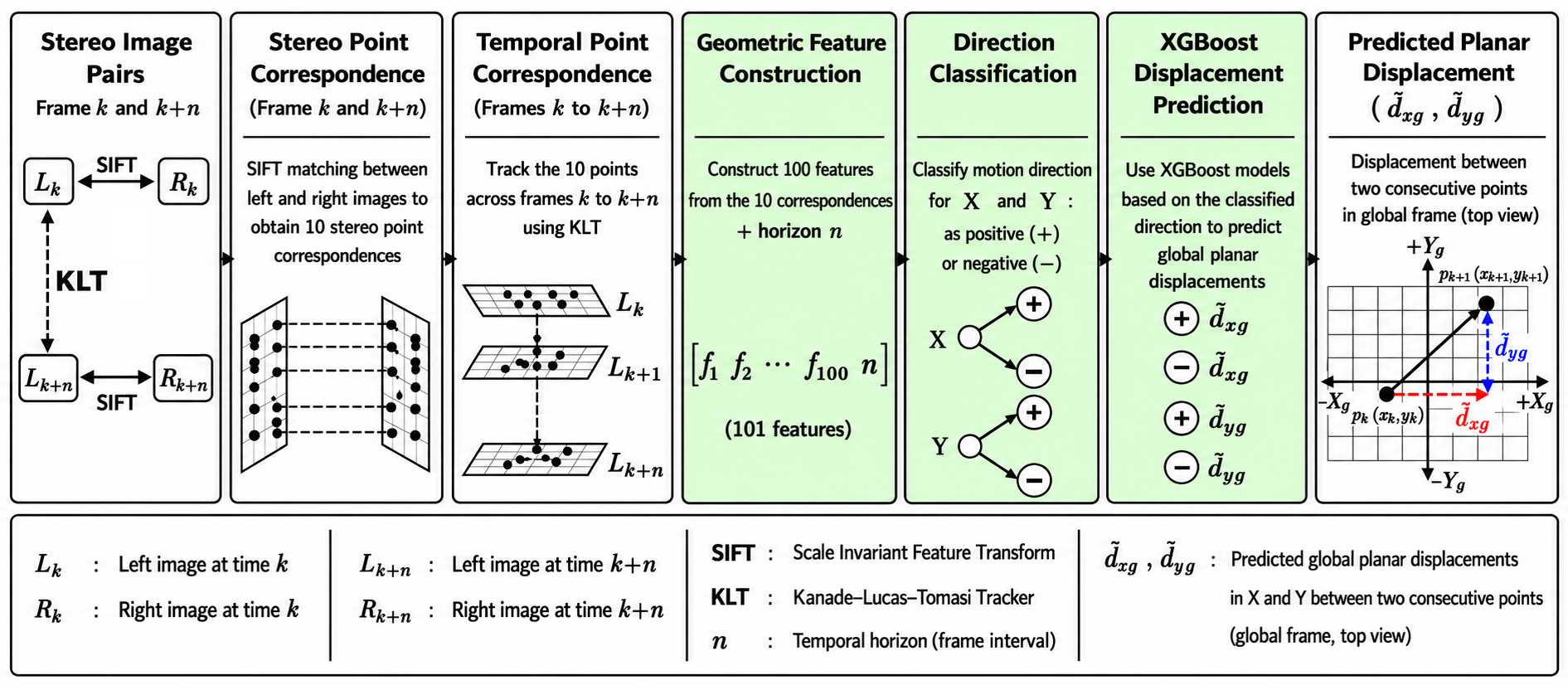}
\caption{Overall framework of the proposed stereo visual navigation method for planar global displacement prediction. Stereo point correspondences and temporal point correspondences are used to construct compact geometric feature vectors that support direction classification and conditional XGBoost based prediction of planar global displacement components.}
\label{fig:VN_pipeline}
\end{figure*}

Displacement based prediction provides a simpler formulation for short horizon vehicle motion estimation. When the target is defined as planar global displacement between synchronized time steps, the prediction problem becomes locally defined and does not require long temporal memory, full trajectory optimization, or map reconstruction. Tree based learning methods such as XGBoost provide scalable prediction with strong performance on structured tabular features \cite{chen2016xgboost}, making them suitable for the proposed framework where stereo geometric measurements are converted into compact features before classification and displacement prediction.

The present work addresses a gap between classical stereo VO, optimization based SLAM and VIO, and deep learning based motion estimation. Existing methods generally focus on full pose estimation, dense depth recovery, mapping, or long sequence based motion learning. In contrast, this study focuses on stereo feature based planar global displacement prediction using 101 geometric features. A conditional prediction structure first classifies displacement direction and then applies specialized XGBoost models for positive and negative motion directions. This formulation preserves geometric interpretability, reduces dependence on complex full state estimation pipelines, and directly targets short horizon planar displacement prediction for AV navigation in GNSS-compromised and GNSS-denied environments.

\section{Proposed Methodology}\label{sec:methodology}

\subsection{System Overview}\label{subsec:system_overview}
The proposed stereo visual navigation framework is designed for planar global displacement prediction of AVs operating in GNSS-compromised and GNSS-denied environments. As illustrated in Fig.~\ref{fig:VN_pipeline}, synchronized stereo image pairs acquired at time steps $k$ and $k+n$ are processed to establish stereo and temporal point correspondences, which are then converted into compact geometric feature representations for displacement prediction. In this study, the temporal horizon is defined as $n \in \{1,2,3,4,5\}$, corresponding to frame separations of one to five synchronized stereo image intervals. At the 20 Hz stereo image acquisition rate, these horizons correspond to 50, 100, 150, 200, and 250 ms, respectively.

Stereo point correspondences are first established between the left and right images at time step $k$ using SIFT \cite{lowe2004distinctive}. The selected stereo points are tracked from frame $k$ to $k+n$ using KLT \cite{lucas1981iterative}. Stereo correspondences are then established at $k+n$, producing matched point quadruples across the synchronized images $(L_k, R_k, L_{k+n}, R_{k+n})$, where $L_k$ and $R_k$ denote the left and right images at $k$, and $L_{k+n}$ and $R_{k+n}$ denote those at $k+n$. Ten valid stereo temporal quadruples are retained, and 101 features are generated from image coordinates, inverse disparity, temporal image displacement, geometric interaction terms, and the temporal horizon $n$. A conditional displacement prediction framework is then applied. The displacement direction is first classified independently for $dx_g$ and $dy_g$, and the corresponding specialized XGBoost prediction models are used to estimate the planar global displacement components $(\hat{dx}_g,\hat{dy}_g)$. This structure enables short-horizon displacement prediction without requiring full trajectory estimation.

\subsection{Stereo Point Correspondence and Temporal Tracking}\label{subsec:feature_tracking}
The proposed visual navigation framework relies on stereo and temporal point correspondences extracted from synchronized stereo image pairs. As illustrated in Fig.~\ref{fig:VN_pipeline}, stereo correspondences are first established between $L_k$ and $R_k$ using the SIFT algorithm \cite{lowe2004distinctive}. Candidate stereo matches are obtained using descriptor similarity and then filtered using descriptor, image-region, disparity, and epipolar consistency constraints. For a valid stereo correspondence, disparity is defined as $\mathrm{disparity}=u_L-u_R$, where $u_L$ and $u_R$ denote the horizontal pixel coordinates of the corresponding feature points in the left and right stereo images, respectively. Disparity provides a depth related cue for feature construction.

After stereo filtering at time step $k$, duplicate correspondences are removed, and a spatially distributed subset of stereo points is selected to improve image coverage. The selected left image points from frame $k$ are tracked to frame $k+n$ using a chained KLT tracker \cite{lucas1981iterative}. Instead of tracking directly between distant frames, the chained formulation tracks points sequentially through intermediate frames, which improves temporal correspondence consistency over the selected horizon.

After temporal tracking, stereo correspondences are established again at time step $k+n$ using the same SIFT based filtering procedure. Each successfully tracked point in $L_{k+n}$ is associated with the nearest filtered stereo point in $L_{k+n}$, subject to a nearest-neighbor association constraint and uniqueness requirement. This process produces valid stereo temporal quadruples spanning the four synchronized images $(L_k, R_k, L_{k+n}, R_{k+n})$, represented as

\begin{equation}
Q_i = 
\left(
L_k^{\,i},
R_k^{\,i},
L_{k+n}^{\,i},
R_{k+n}^{\,i}
\right)
\label{eq:quadruple}
\end{equation}
where $Q_i$ denotes the $i$-th stereo temporal quadruple. The first ten valid quadruples that satisfy the stereo consistency, spatial diversity, temporal tracking, and stereo association constraints are retained for feature construction:

\begin{equation}
\mathcal{Q}
=
\left\{
Q_1,Q_2,\ldots,Q_{10}
\right\}.
\label{eq:quadruple_set}
\end{equation}

\subsection{Geometric Input Feature Generation}\label{subsec:feature_construction}
After ten valid stereo temporal quadruples are retained, each quadruple is converted into a compact set of geometric features. The purpose of this stage is to represent the image space motion, stereo depth cue, and temporal horizon in a structured form suitable for displacement prediction.

For the \(i\)-th selected quadruple, the left image coordinates at time steps \(k\) and \(k+n\) are denoted as \((u_{k,i},v_{k,i})\) and \((u_{k+n,i},v_{k+n,i})\), respectively. The stereo disparities at the two time steps are computed from the horizontal coordinate difference between corresponding left and right points as

\begin{equation}
\mathrm{disparity}_{t,i}=u_{L,t,i}-u_{R,t,i},
\qquad t\in\{k,k+n\}
\label{eq:disparity}
\end{equation}

Inverse disparity terms are used as compact depth related measurements because disparity is inversely related to scene depth in stereo geometry.

The temporal image displacement of each tracked point is defined as

\begin{equation}
du_i=u_{k+n,i}-u_{k,i},
\qquad
dv_i=v_{k+n,i}-v_{k,i}
\label{eq:temporal_displacement}
\end{equation}

To couple image motion with the stereo depth cue, two additional interaction terms are constructed by multiplying the temporal image displacement components by the inverse disparity at time step \(k\). Therefore, the feature set for the \(i\)-th quadruple is written as

\[
\mathbf{f}_i =
\left[
u_{k,i},
v_{k,i},
u_{k+n,i},
v_{k+n,i},
\frac{1}{\mathrm{disparity}_{k,i}},
\frac{1}{\mathrm{disparity}_{k+n,i}},
\right.
\]

\[
\left.
du_i,
dv_i,
\frac{du_i}{\mathrm{disparity}_{k,i}},
\frac{dv_i}{\mathrm{disparity}_{k,i}}
\right].
\]

Since ten stereo temporal quadruples are retained for each frame pair, the point based feature set contains \(10 \times 10 = 100\) features. The temporal horizon \(n\) is then appended as an additional feature to represent the frame separation between the two synchronized image observations. The final feature vector is therefore expressed as

\begin{equation}
\mathbf{F}
=
\left[
f_{1,1},\ldots,f_{1,10},
\ldots,
f_{10,1},\ldots,f_{10,10},
n
\right]
\in \mathbb{R}^{101}
\label{eq:feature_vector}
\end{equation}
resulting in 101 features per prediction sample. The feature groups used in this representation are summarized in Table~\ref{tab:feature_groups}.

\begin{table}[t]
\caption{Summary of the Constructed Geometric Features}
\label{tab:feature_groups}
\centering
\begin{tabular}{l c}
\hline
Feature group & Number of features \\
\hline
Image coordinates at $k$ and $k+n$ & 40 \\
Inverse disparity terms & 20 \\
Temporal image displacement terms & 20 \\
Motion-depth interaction terms & 20 \\
Temporal horizon $n$ & 1 \\
\hline
Total & 101 \\
\hline
\end{tabular}
\end{table}

\subsection{Ground Truth Target}\label{subsec:ground_truth}

Ground-truth displacement targets are generated from the global vehicle position provided by the VICON motion capture system. Let \((x_k,y_k)\) and \((x_{k+n},y_{k+n})\) denote the global vehicle positions at time steps \(k\) and \(k+n\), respectively. The planar global displacement components are computed as

\begin{equation}
\begin{aligned}
dx_g &= x_{k+n}-x_k \\
dy_g &= y_{k+n}-y_k
\end{aligned}
\label{eq:global_displacement_targets}
\end{equation}
where \(dx_g\) and \(dy_g\) represent the ground-truth displacement components expressed in the global reference frame. These displacement values serve as the prediction targets for the machine learning framework.

For each synchronized image pair separated by a temporal horizon \(n\), the corresponding VICON position measurements are used to compute \(dx_g\) and \(dy_g\). Consequently, each learning sample consists of the 101-dimensional geometric input feature vector defined in Section~\ref{subsec:feature_construction} and the associated planar global displacement targets \((dx_g,dy_g)\).

\subsection{Motion Direction Classification Framework}\label{subsec:classification}
The geometric feature representation described in the previous subsection is used for both motion direction classification and displacement prediction. Before displacement prediction, the direction of motion is first classified independently for the global displacement components \(dx_g\) and \(dy_g\). This classification stage enables the prediction problem to be decomposed into simpler and more homogeneous subproblems.

A single prediction model trained using both positive and negative displacement samples must simultaneously learn multiple motion regimes and directional patterns. Since the geometric relationships between image motion, stereo disparity, and vehicle displacement vary with the direction of motion, the resulting feature distributions can become more complex. Consequently, learning a single mapping between the visual features and the displacement target may increase prediction complexity and reduce prediction performance.

To address this challenge, binary XGBoost classifiers are first employed to determine the displacement direction for the global displacement components \(dx_g\) and \(dy_g\). The classifier outputs are defined as

\begin{equation}
C_{dx}=
\begin{cases}
1, & dx_g \ge 0 \\
0, & dx_g < 0
\end{cases},
\qquad
C_{dy}=
\begin{cases}
1, & dy_g \ge 0 \\
0, & dy_g < 0
\end{cases}
\label{eq:direction_classification}
\end{equation}
where a class label of 1 corresponds to a positive displacement direction and a class label of 0 corresponds to a negative displacement direction.

The same 101 geometric features described in Section~\ref{subsec:feature_construction} are used as inputs to both classifiers. Based on the predicted displacement direction, the corresponding positive or negative displacement prediction model is selected. This conditional framework reduces the complexity of the prediction task by allowing each prediction model to learn a more specialized relationship between the visual observations and the target displacement. As illustrated in Fig.~\ref{fig:VN_pipeline}, the classification stage serves as an intermediate decision layer between geometric feature construction and planar global displacement prediction.

\subsection{Planar Global Displacement Prediction}\label{subsec:prediction}

After the displacement direction is classified, planar global displacement prediction is performed using specialized XGBoost prediction models. Four prediction models are trained independently: two models are used for the global \(x\)-axis displacement component and two models are used for the global \(y\)-axis displacement component. Specifically, \(M_{dx}^{+}\) and \(M_{dx}^{-}\) are trained for positive and negative \(dx_g\) samples, respectively, while \(M_{dy}^{+}\) and \(M_{dy}^{-}\) are trained for positive and negative \(dy_g\) samples, respectively.

The same 101 geometric features described in Section~\ref{subsec:feature_construction} are used as the input feature vector for all prediction models. The classifier outputs defined in Eq.~(\ref{eq:direction_classification}) are used to select the appropriate prediction model. The conditional prediction framework is expressed as

\begin{equation}
\hat{dx}_g = M_{dx}^{C_{dx}}(\mathbf{F}),
\qquad
\hat{dy}_g = M_{dy}^{C_{dy}}(\mathbf{F})
\label{eq:conditional_prediction}
\end{equation}
where \(M_{dx}^{0}\) and \(M_{dx}^{1}\) denote the negative and positive \(dx_g\) prediction models, respectively, while \(M_{dy}^{0}\) and \(M_{dy}^{1}\) denote the negative and positive \(dy_g\) prediction models. The classifier outputs \(C_{dx}\) and \(C_{dy}\) defined in Eq.~(\ref{eq:direction_classification}) determine which prediction model is selected.

This conditional prediction structure allows each XGBoost model to learn a displacement mapping from a more homogeneous subset of the data. Instead of forcing one model to represent both positive and negative displacement directions, the proposed framework separates the prediction task according to the classified motion direction. This design reduces the complexity of the learned mapping and supports more stable short horizon displacement prediction.

The output of the framework is the predicted planar global displacement  between time steps \(k\) and \(k+n\), expressed as

\begin{equation}
\hat{\mathbf{d}}_g =
\begin{bmatrix}
\hat{dx}_g \\
\hat{dy}_g
\end{bmatrix}.
\label{eq:global_displacement_vector}
\end{equation}

The predicted displacements can be accumulated recursively to reconstruct a planar vehicle trajectory according to

\begin{equation}
\hat{\mathbf{p}}(k+1)
=
\hat{\mathbf{p}}(k)
+
\hat{\mathbf{d}}_g(k),
\label{eq:trajectory_reconstruction}
\end{equation}
where \(\hat{\mathbf{p}}(k)\) denotes the predicted planar position and \(\hat{\mathbf{d}}_g(k)\) represents the predicted displacement between time steps.

\begin{figure*}[t]
\centering
\includegraphics[width=0.99\textwidth]{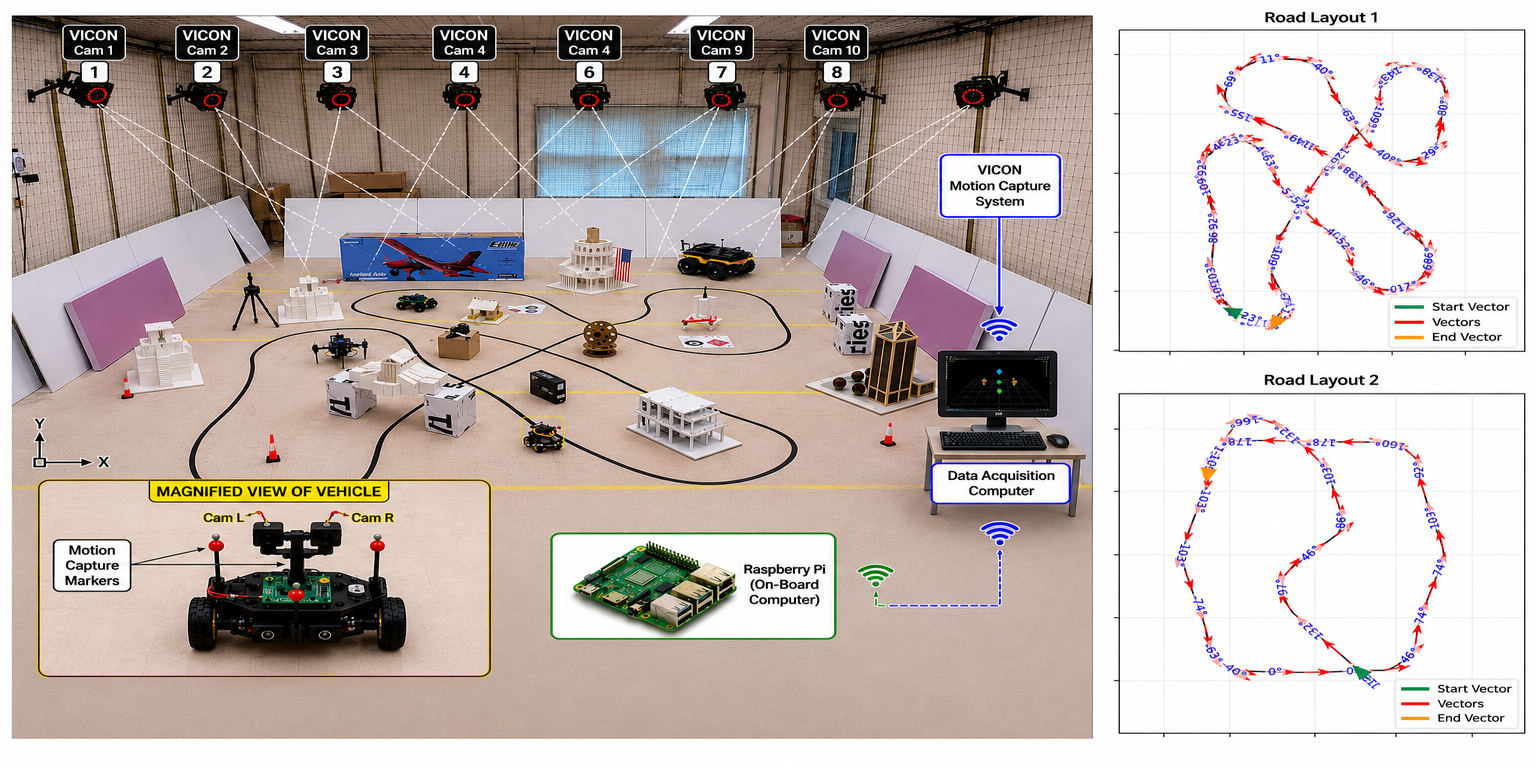}
\caption{Experimental platform. The setup consists of a miniature urban environment instrumented with a VICON motion capture system, a vehicle equipped with stereo cameras and onboard data acquisition hardware, and representative road layouts used to generate vehicle motion trajectories.}
\label{fig:experimental_platform}
\end{figure*}

\section{Experimental Platform and Data Collection}\label{sec:experimental_platform}

To evaluate the proposed vision-based localization framework, an indoor experimental platform is developed consisting of a miniature urban environment, an instrumented differential drive vehicle, a VICON motion capture system, and a synchronized data acquisition computer. The complete experimental setup is illustrated in Fig.~\ref{fig:experimental_platform}.

\subsection{Miniature Urban Test Environment}
\label{subsec:urban_environment}

The experimental environment is designed to emulate representative urban navigation scenarios while maintaining highly accurate (mm level) ground-truth measurements. A miniature city containing roads, intersections, buildings, and environmental structures is constructed within a VICON motion capture area. Multiple road and city layouts are designed to capture diverse vehicle motions and viewing conditions, with representative examples shown on the right side of Fig.~\ref{fig:experimental_platform}. These include straight, curved, and crossing path sections, exposing the vehicle to a wide range of translational and rotational motions and varying visual perspectives.

The miniature urban structures introduce visual diversity and create feature-rich scenes for stereo correspondence and temporal feature tracking. As the vehicle traverses different routes, the cameras observe buildings and environmental landmarks from multiple viewpoints, producing substantial variation in both vehicle motion and visual appearance.

\subsection{Vehicle Platform Design and Sensor Configuration}
\label{subsec:vehicle_platform}

\begin{figure}[t]
\centering
\includegraphics[width=0.99\columnwidth]{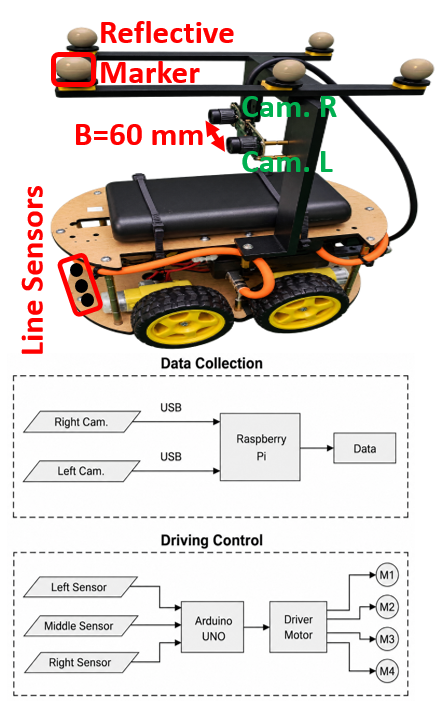}
\caption{Vehicle hardware configuration (top) and data acquisition and driving control architectures (bottom).}
\label{fig:vehicle_platform}
\end{figure}

The vehicle used throughout this study is shown in Fig.~\ref{fig:vehicle_platform}. The platform consists of a differential-drive robotic vehicle with an overall length of approximately 225 mm. The vehicle integrates a stereo vision system, an onboard Raspberry Pi computer for image data collection, and a dedicated control subsystem for driving on the road. The proposed visual displacement prediction framework is independent of the vehicle steering mechanism and can therefore be applied to other vehicle configurations, including Ackermann-steered platforms.

As illustrated in the middle portion of Fig.~\ref{fig:vehicle_platform}, the data collection architecture is centered around a Raspberry Pi 4, which serves as the onboard computing unit. The Raspberry Pi receives synchronized image streams from the left and right stereo cameras through USB interfaces. The collected stereo image data are recorded and stored for subsequent processing and model development.

The bottom portion of Fig.~\ref{fig:vehicle_platform} presents the vehicle control architecture. Three line-following sensors, mounted on the left, middle, and right sides under the vehicle, provide road-tracking information to an Arduino Uno controller. Based on the sensor measurements, the Arduino generates control commands that are transmitted to the motor driver module, which independently actuates the four drive motors. This architecture enables repeatable automated traversal of the road layouts used during data collection.

The physical implementation of the vehicle is shown on the top portion of Fig.~\ref{fig:vehicle_platform}. The vehicle is equipped with a binocular USB stereo camera module based on the OmniVision OV9281 monochrome global-shutter sensor and dual fixed-focus M12 lenses. The stereo cameras are mounted on a rigid frame with a baseline of 60 mm to provide synchronized stereo image pairs for depth estimation and motion analysis. Stereo images are recorded at 20 Hz during the experiments.

Multiple reflective markers are attached to the upper frame of the vehicle to enable continuous tracking by the VICON motion capture system. Together, the stereo camera system and VICON measurements provide synchronized visual data and ground-truth displacement information for dataset generation and model evaluation.

\subsection{VICON Ground Truth}
\label{subsec:vicon}

Vehicle position and orientation ground truth are obtained using the VICON motion capture system shown in Fig.~\ref{fig:experimental_platform}. VICON cameras distributed around the perimeter of the field continuously track the reflective markers mounted on the vehicle at 100 Hz. The high sampling rate provides accurate and smooth position and orientation measurements that serve as ground truth for model development and evaluation.

\subsection{Synchronization and Dataset Preparation}
\label{subsec:synchronization}

Stereo images are recorded at 20 Hz, and VICON ground-truth data are acquired at 100 Hz. The stereo image and VICON data streams are synchronized using timestamp-based alignment and merged into a unified dataset. All collected data are stored through the data acquisition computer for subsequent processing. The vehicle operated at a mean planar speed of $0.154$ m/s with a standard deviation of $0.064$ m/s over the collected dataset.

Consecutive stereo image pairs are associated with the corresponding VICON measurements to generate the learning samples used throughout this study. The resulting image sequences and ground-truth displacement measurements are used for feature construction, classification, and displacement prediction.

\section{Evaluation and Results}\label{sec:results}
This section presents the experimental evaluation of the proposed vision-based localization framework. The performance of the classification stage is first examined to assess its ability to identify the direction of vehicle motion along the global $x$ and $y$ axes. The displacement prediction models are then evaluated using independent validation and test data. Finally, the overall strengths, limitations, and practical implications of the proposed approach are discussed.

\subsection{Stereo Correspondence and Temporal Tracking Parameters}
\label{subsec:tracking_parameters}
The stereo correspondence, temporal tracking, and quadruple selection stages are implemented using the parameter settings summarized in Table~\ref{tab:quadruple_selection_parameters}. Candidate stereo matches are filtered using the Lowe ratio test~\cite{lowe2004distinctive}, region of interest constraints, disparity constraints, and epipolar validation. The region of interest excluded 8\% of the image width and height from each image boundary, and the disparity gate retained correspondences with disparities between 1 and 200 pixels. In the epipolar validation step, a fundamental matrix is estimated using RANSAC, and stereo matches with an average epipolar distance larger than 2 pixels are rejected.

After stereo filtering at time step $k$, duplicate correspondences are removed using a 0.5-pixel tolerance. A minimum spacing of 50 pixels is first enforced between selected left image points to encourage spatial distribution. If fewer candidates are obtained, the spacing constraint is relaxed to 30 pixels. Up to $20\times10$ initial candidates are considered for temporal tracking and quadruple construction. Chained KLT tracking is performed using a $40\times40$ base window size and a forward backward consistency threshold of $30\sqrt{n}$ pixels. At time step $k+n$, each successfully tracked point is associated with the nearest filtered stereo correspondence within a 25-pixel threshold. The first ten valid stereo temporal quadruples satisfying these constraints are retained for feature construction.

\begin{table}[t]
\centering
\caption{Summary of Stereo Temporal Quadruple Selection Parameters}
\label{tab:quadruple_selection_parameters}
\begin{tabular}{l c}
\hline
Parameter & Value \\
\hline
Lowe ratio threshold & 0.85 \\
ROI trim fraction & 0.08 \\
Minimum disparity & 1 pixel \\
Maximum disparity & 200 pixels \\
Epipolar distance threshold & 2 pixels \\
Duplicate tolerance & 0.5 pixels \\
Minimum spatial spacing & 50 pixels \\
Relaxed spatial spacing & 30 pixels \\
Candidate multiplier & 20 \\
Base KLT window size & $40\times40$ pixels \\
Base KLT forward backward threshold & $30\sqrt{n}$ pixels \\
Stereo association threshold at $k+n$ & 25 pixels \\
Number of retained quadruples & 10 \\
\hline
\end{tabular}
\end{table}




\subsection{Classical Kabsch--RANSAC Baseline}
\label{subsec:kabsch_ransac_baseline}

A classical geometry-based baseline is evaluated for trajectory-level comparison using rigid Kabsch alignment~\cite{kabsch1976solution} with RANSAC-based outlier rejection~\cite{fischler1981random}. To ensure a consistent comparison with the proposed framework, the baseline is simulated using the same ten stereo-temporal quadruples $Q=\{Q_1,Q_2,\ldots,Q_{10}\}$ defined in Eq.~(2). Therefore, both the proposed learning-based method and the classical baseline are evaluated from the same stereo-temporal correspondence points.

For each quadruple, the corresponding stereo points at time steps $k$ and $k+n$ are reconstructed in 3D using rectified stereo geometry with a fixed global depth scale factor. The depth values for the $i$-th correspondence are computed as
\begin{equation}
\begin{aligned}
Z_{k,i} &= \xi f_x B
\frac{1}{u_{L,k,i}-u_{R,k,i}}, \\
Z_{k+n,i} &= \xi f_x B
\frac{1}{u_{L,k+n,i}-u_{R,k+n,i}} .
\end{aligned}
\end{equation}
where $f_x$ is the focal length, $B$ is the stereo baseline, and $\xi$ is the fixed depth scale factor. The scale factor $\xi=0.25$ was empirically selected using the complete dataset by choosing the value that provided the closest overall agreement between the Kabsch--RANSAC and VICON displacements. The same dataset is used for the proposed method, but the scale factor is applied only to the classical baseline. The reconstructed 3D point sets are then aligned using Kabsch within RANSAC. The scale factor remains fixed for all samples.

For trajectory-level evaluation, absolute trajectory error (ATE) is used to measure accumulated position error between the reconstructed and ground-truth trajectories. Let $\mathbf{p}_k=[x_k,y_k]^T$ and $\hat{\mathbf{p}}_k=[\hat{x}_k,\hat{y}_k]^T$ denote the ground-truth and reconstructed planar positions at trajectory sample $k$, respectively. The ATE is computed as
\begin{equation}
\mathrm{ATE}
=
\sqrt{
\frac{1}{N}
\sum_{k=1}^{N}
\left\|
\mathbf{p}_k-\hat{\mathbf{p}}_k
\right\|_2^2
}.
\end{equation}
The translational relative pose error (RPE) is computed from displacement increments. Let $\mathbf{d}_k=\mathbf{p}_{k+n}-\mathbf{p}_k$ and $\hat{\mathbf{d}}_k=\hat{\mathbf{p}}_{k+n}-\hat{\mathbf{p}}_k$ denote the ground-truth and reconstructed planar displacement increments. The translational RPE is computed as
\begin{equation}
\mathrm{RPE}_{\mathrm{trans}}
=
\sqrt{
\frac{1}{N}
\sum_{k=1}^{N}
\left\|
\mathbf{d}_k-\hat{\mathbf{d}}_k
\right\|_2^2
}.
\end{equation}

The baseline configuration is summarized in Table~\ref{tab:kabsch_ransac_parameters}. In the final trajectory-level evaluation, the Kabsch--RANSAC baseline produced an ATE of 899.40 mm and a translational RPE of 38.7 mm.

\begin{table}[t]
\centering
\caption{Summary of Classical Kabsch--RANSAC Baseline Configuration}
\label{tab:kabsch_ransac_parameters}
\begin{tabular}{l c}
\hline
Parameter & Value \\
\hline
Input correspondences & Same ten quadruples as Eq.~(2) \\
Depth scale factor $\xi$ & 0.25 \\
Rigid alignment & Kabsch \\
Outlier rejection & RANSAC \\
RANSAC sample size & 3 correspondences \\
Minimum inliers & 4 correspondences \\
\hline
\end{tabular}
\end{table}

\subsection{Classification Results}\label{subsec:classification_results}

\begin{table}[b]
\centering
\caption{XGBoost hyperparameters for $dx_g$ and $dy_g$ classification.}
\label{tab:xgb_classifier_parameters}
\begin{tabular}{lcc}
\hline
Parameter & $dx_g$ Classifier & $dy_g$ Classifier \\
\hline
Objective & binary:logistic & binary:logistic \\
Number of Trees & 1400 & 1200 \\
Maximum Depth & 6 & 6 \\
Learning Rate & 0.018 & 0.014 \\
Minimum Child Weight & 5 & 6 \\
Gamma & 0.12 & 0.15 \\
Subsample Ratio & 0.90 & 0.84 \\
Column Sampling Ratio & 0.90 & 0.84 \\
L2 Regularization ($\lambda$) & 5.5 & 8.0 \\
L1 Regularization ($\alpha$) & 0.2 & 0.4 \\
Classification Threshold & 0.4850 & 0.5075 \\
Evaluation Metric & \multicolumn{2}{c}{Binary Logloss and Classification Error Rate} \\
\hline
\end{tabular}
\end{table}




Both classifiers are trained using the same 101 features described in Section~\ref{subsec:feature_construction}.

For the classification stage, a transition region of $\pm5$ mm is defined around zero displacement. Considering the vehicle length of approximately 225 mm, displacements within this range represent less than 3\% of the vehicle length and are comparable to the uncertainty introduced by image noise, feature localization errors, stereo correspondence mismatches, disparity estimation errors, and synchronization effects. In practical navigation scenarios, such small displacements correspond to minimal vehicle motion and provide limited directional and motion information. Consequently, displacement sign classification is performed only for motions outside the $\pm5$ mm transition region, where positive and negative movement directions can be more reliably distinguished.

After excluding samples within the transition region, the resulting learning dataset contains 72,125 samples. Each learning sample consists of 101 features and its corresponding longitudinal and lateral displacement targets, and is processed independently without using preceding or subsequent samples as sequential inputs. The dataset is randomly divided into training, validation, and testing subsets using a stratified split of 70\%, 15\%, and 15\%, respectively, to preserve class balance across all partitions.

Both classifiers are implemented using the XGBoost framework. Separate hyperparameter configurations are selected for the longitudinal and lateral displacement classifiers and are summarized in Table~\ref{tab:xgb_classifier_parameters}. During training, binary logloss and classification error rate are monitored. For a sample set of size $N$, the binary logloss is defined as
\begin{equation}
\mathcal{L}_{\log}
=
-\frac{1}{N}
\sum_{i=1}^{N}
\left[
y_i \log(p_i)
+
(1-y_i)\log(1-p_i)
\right],
\end{equation}
where $N$ is the number of samples in the evaluated dataset, $y_i \in \{0,1\}$ is the true class label of the $i$-th sample, and $p_i$ is the predicted probability that the $i$-th sample belongs to the positive class. The classification error rate is defined as
\begin{equation}
\mathrm{Error}
=
\frac{FP+FN}{TP+TN+FP+FN},
\end{equation}
where $TP$, $TN$, $FP$, and $FN$ denote true positives, true negatives, false positives, and false negatives, respectively. Classification performance is evaluated using accuracy, precision, sensitivity, specificity, F1-score, and area under the receiver operating characteristic curve (AUC).

\begin{table}[t]
\centering
\caption{Performance of the proposed displacement sign classifiers. All values are reported in percent.}
\label{tab:classifier_results}
\scriptsize
\begin{tabular}{lccccc}
\hline
Classifier & Accuracy & Sensitivity & Specificity & F1-score & AUC \\
\hline
$dx_g$ Validation & 88.19 & 87.97 & 88.39 & 88.02 & 95.00 \\
$dx_g$ Test       & 88.50 & 88.06 & 88.92 & 88.22 & 95.50 \\
\hline
$dy_g$ Validation & 88.33 & 88.45 & 88.21 & 88.36 & 95.30 \\
$dy_g$ Test       & 88.00 & 87.56 & 88.46 & 88.21 & 95.29 \\
\hline
\end{tabular}
\end{table}

\subsubsection{Longitudinal Displacement Classification ($dx_g$)}

\begin{figure}[t]
\centering
\includegraphics[width=0.7\columnwidth]{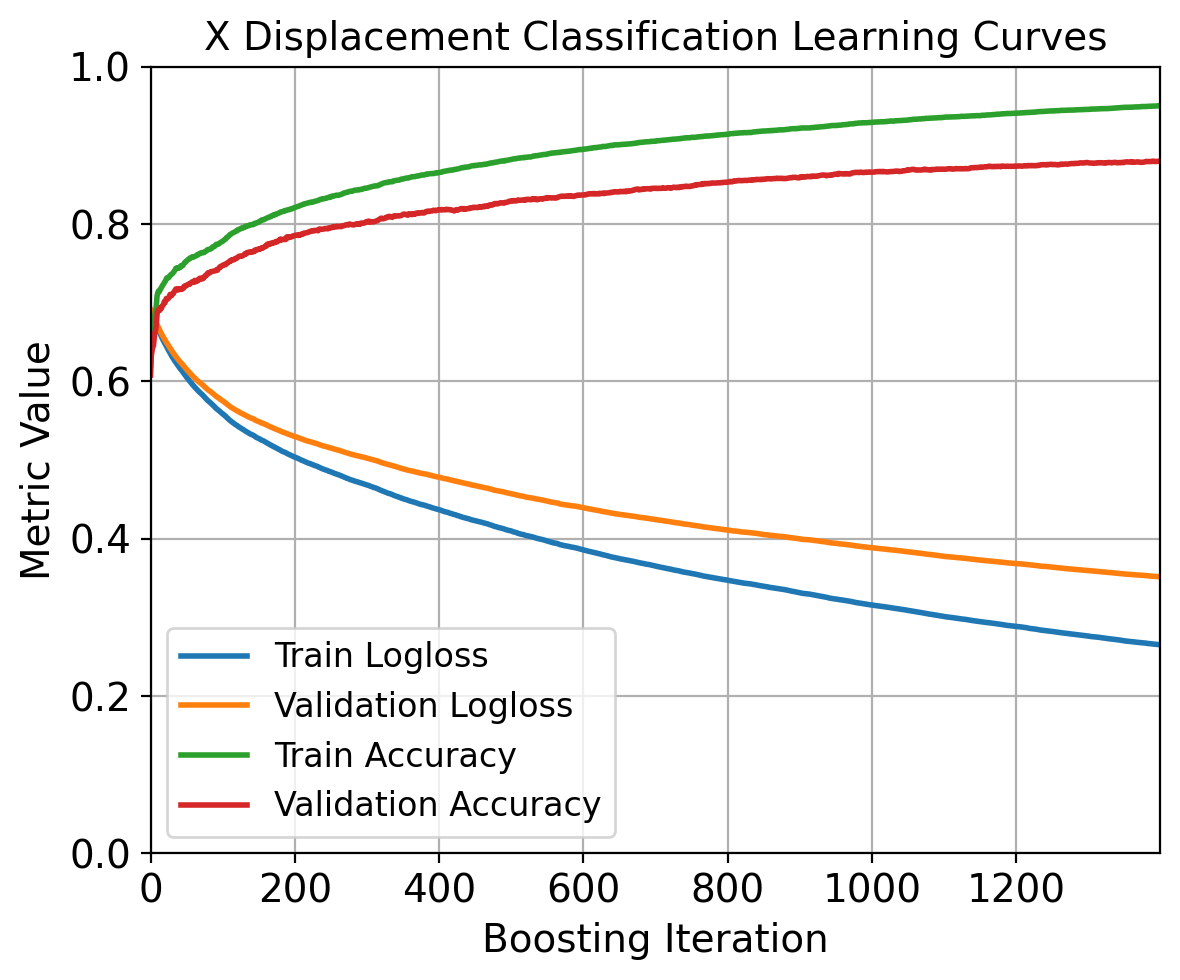}
\caption{Learning curves for the $dx_g$ sign classifier.}
\label{fig:dxg_class_learning_curves}
\end{figure}

\begin{figure}
\centering
\includegraphics[width=0.7\columnwidth]{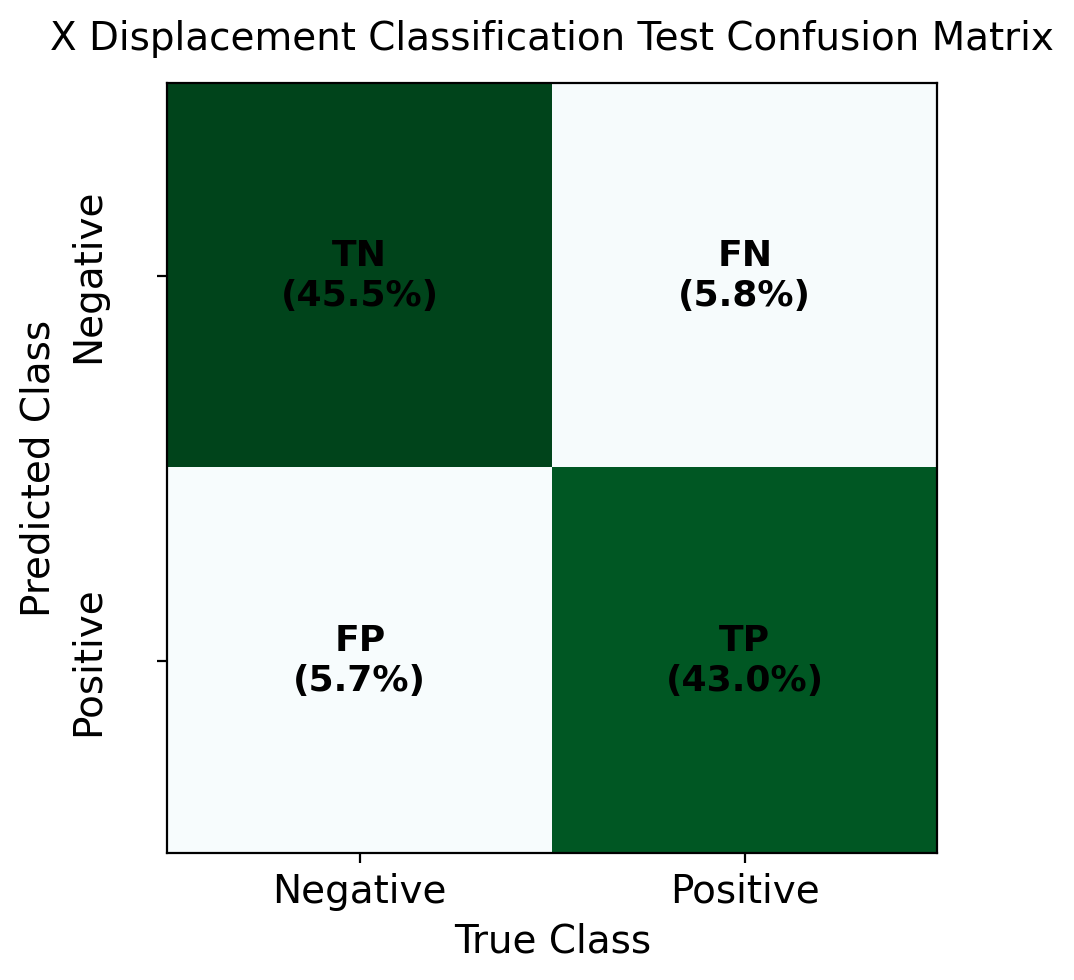}
\caption{Test confusion matrix for the $dx_g$ sign classifier.}
\label{fig:dxg_confusion_matrix}
\end{figure}

The performance of the longitudinal displacement sign classifier is illustrated in Fig.~\ref{fig:dxg_class_learning_curves} and Fig.~\ref{fig:dxg_confusion_matrix}. The learning curves in Fig.~\ref{fig:dxg_class_learning_curves} show stable convergence, with decreasing logloss and increasing classification accuracy over the boosting iterations. The validation and test results reported in Table~\ref{tab:classifier_results} are closely matched, with accuracies of 88.19\% and 88.50\%, respectively, and AUC values of 95.00\% and 95.50\%. This consistency indicates good generalization on unseen data.

The test confusion matrix in Fig.~\ref{fig:dxg_confusion_matrix} further shows that most samples are correctly classified, confirming that the geometric feature representation provides sufficient information to distinguish positive and negative $dx_g$ displacement before magnitude prediction.

\subsubsection{Lateral Displacement Classification ($dy_g$)}
\begin{figure}[t]
\centering
\includegraphics[width=0.7\columnwidth]{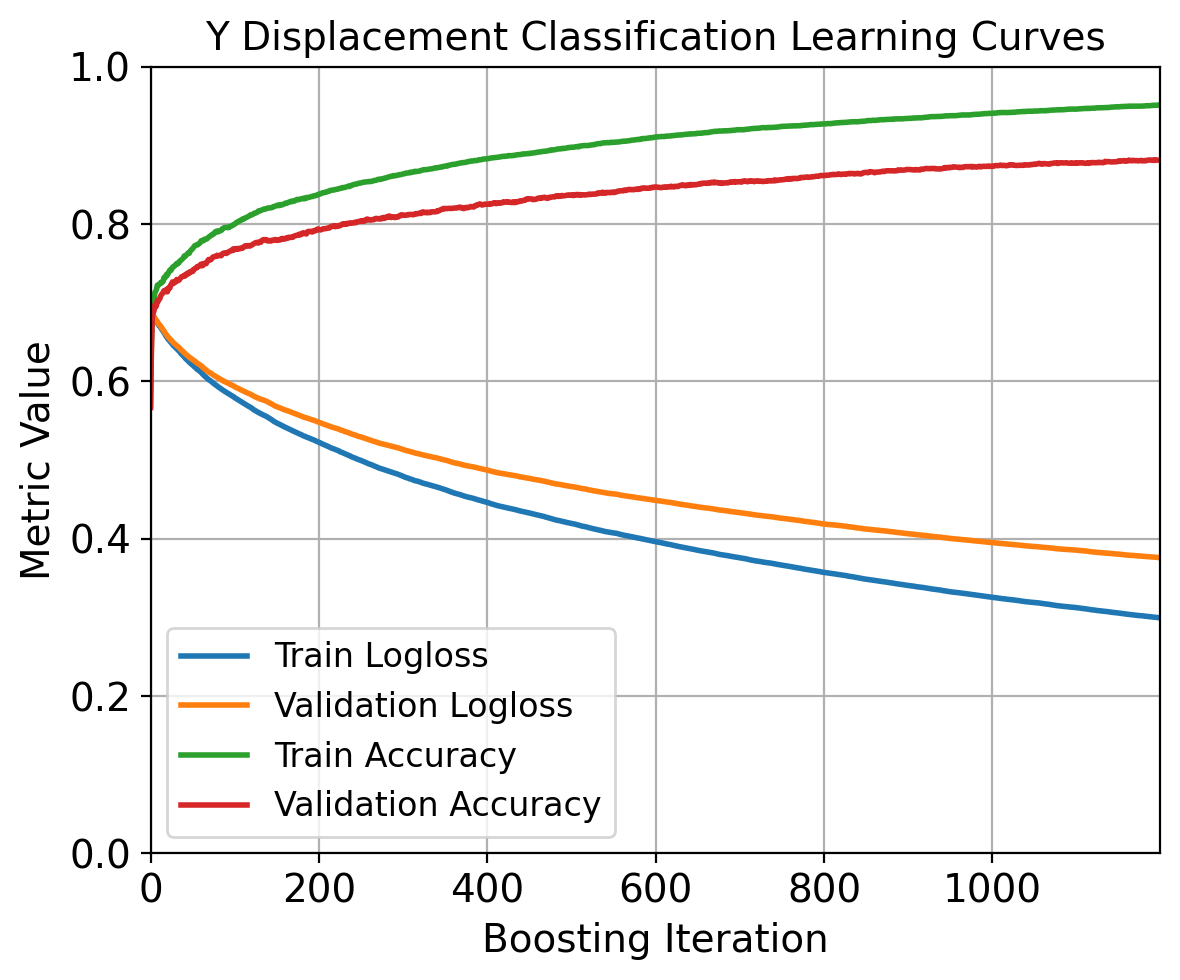}
\caption{Learning curves for the $dy_g$ sign classifier.}
\label{fig:dyg_class_learning_curves}
\end{figure}

\begin{figure}[t]
\centering
\includegraphics[width=0.7\columnwidth]{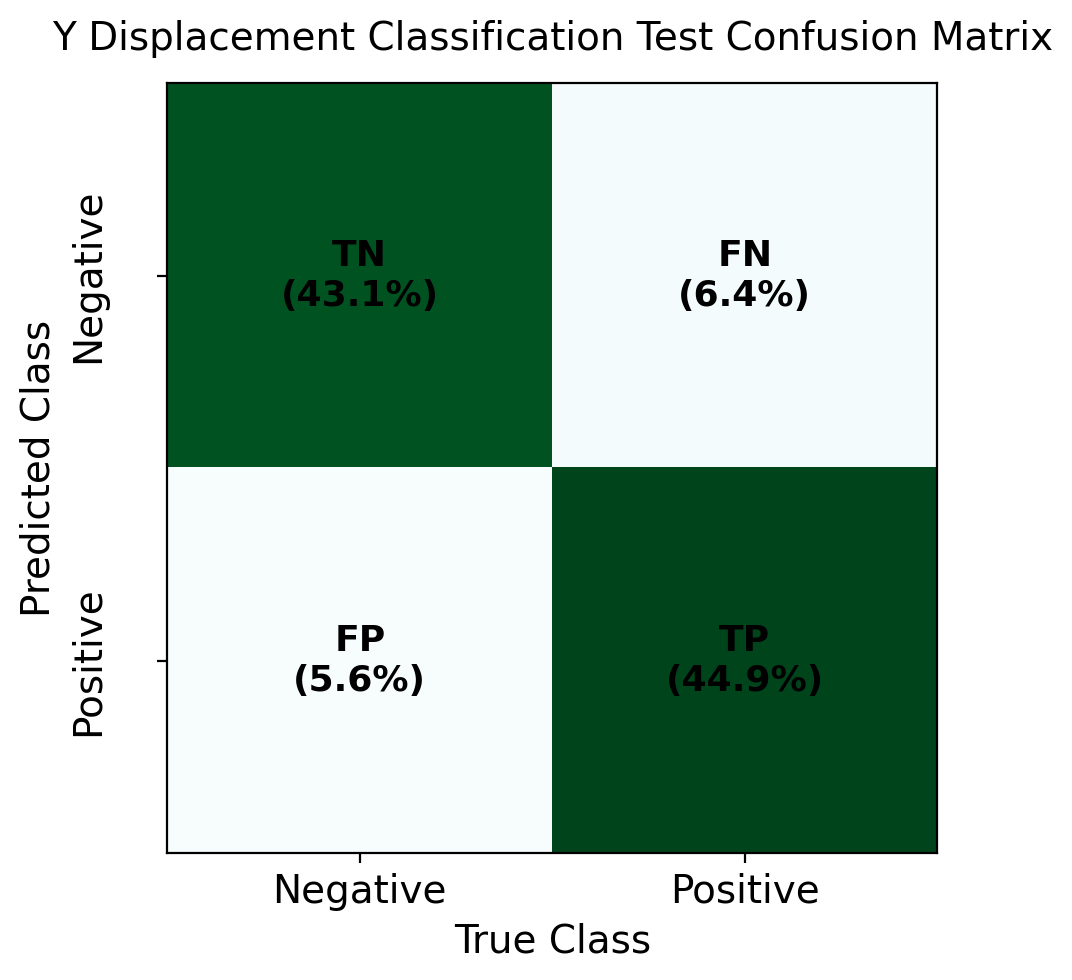}
\caption{Test confusion matrix for the $dy_g$ sign classifier.}
\label{fig:dyg_confusion_matrix}
\end{figure}

The performance of the lateral displacement sign classifier is illustrated in Fig.~\ref{fig:dyg_class_learning_curves} and Fig.~\ref{fig:dyg_confusion_matrix}. The learning curves in Fig.~\ref{fig:dyg_class_learning_curves} show stable convergence, with decreasing logloss and increasing classification accuracy over the boosting iterations. As reported in Table~\ref{tab:classifier_results}, the validation and test results remain closely matched, with accuracies of 88.33\% and 88.00\%, respectively. The test AUC reaches 95.29\%, indicating consistent generalization for lateral displacement sign classification.

The test confusion matrix in Fig.~\ref{fig:dyg_confusion_matrix} shows that most samples are correctly classified, confirming that the extracted geometric features provide useful information for distinguishing positive and negative $dy_g$ displacement before magnitude prediction.

\subsection{Prediction Results}\label{subsec:prediction_results}

For displacement magnitude prediction, the sign classification framework described in Section~\ref{subsec:classification_results} is first applied to determine the direction of motion. The classifier output is then used to select the appropriate prediction model corresponding to the estimated motion direction. Consequently, four independent XGBoost prediction models are developed: negative $dx_g$, positive $dx_g$, negative $dy_g$, and positive $dy_g$.

All prediction models use the same 101 features and learning dataset described in Section \ref{subsec:classification_results}. The samples associated with each motion direction follow the same random stratified training, validation, and testing split of 70\%, 15\%, and 15\%, respectively. During model development, only the training and validation datasets are used for parameter optimization and early stopping. The test dataset remains completely unseen throughout the training process and is used exclusively for final performance evaluation.

All displacement predictors are implemented using the XGBoost regression framework, and their hyperparameter configurations are summarized in Table~\ref{tab:xgb_regressor_parameters}. The corresponding prediction performance is reported in Table~\ref{tab:prediction_results} using the mean absolute error (MAE), root mean squared error (RMSE), and coefficient of determination ($R^2$).

\begin{table}[t]
\centering
\caption{XGBoost predictor hyperparameters.}
\label{tab:xgb_regressor_parameters}
\scriptsize
\begin{tabular}{lcccc}
\hline
Parameter & Neg. $dx_g$ & Pos. $dx_g$ & Neg. $dy_g$ & Pos. $dy_g$ \\
\hline
Number of trees & 1800 & 1600 & 1800 & 1800 \\
Maximum depth & 5 & 5 & 4 & 4 \\
Learning rate & 0.016 & 0.018 & 0.020 & 0.020 \\
Subsample ratio & 0.80 & 0.78 & 0.86 & 0.86 \\
Column sampling ratio & 0.75 & 0.72 & 0.84 & 0.84 \\
Minimum child weight & 8 & 8 & 6 & 6 \\
Gamma & 0.18 & 0.20 & 0.10 & 0.10 \\
L2 regularization & 10.0 & 12.0 & 7.0 & 7.0 \\
L1 regularization & 0.8 & 1.0 & 0.4 & 0.4 \\
Objective & SE & SE & SE & SE \\
Evaluation metric & RMSE & RMSE & RMSE & RMSE \\
Early stopping rounds & 160 & 160 & 160 & 160 \\
\hline
\end{tabular}
\end{table}

\begin{table}[t]
\centering
\caption{Prediction performance on validation and test datasets.}
\label{tab:prediction_results}
\begin{tabular}{lccc}
\hline
Model & MAE [mm] & RMSE [mm] & $R^2$ \\
\hline

Negative $dx_g$ (Val) & 4.8115 & 6.7080 & 0.8370 \\
Negative $dx_g$ (Test)       & 4.7914 & 6.6537 & 0.8393 \\
\hline

Positive $dx_g$ (Val) & 4.4658 & 6.3387 & 0.8671 \\
Positive $dx_g$ (Test)       & 4.4592 & 6.3640 & 0.8619 \\
\hline

Negative $dy_g$ (Val) & 5.0378 & 6.9205 & 0.7436 \\
Negative $dy_g$ (Test)       & 4.9193 & 6.8539 & 0.7455 \\
\hline

Positive $dy_g$ (Val) & 4.7655 & 6.6353 & 0.7597 \\
Positive $dy_g$ (Test)       & 4.5599 & 6.3929 & 0.7746 \\
\hline

\end{tabular}
\end{table}

\subsubsection{Single-Model Prediction Without Direction Classification}

To evaluate the effect of the proposed motion-direction classification stage, a baseline experiment is conducted without separating positive and negative displacement samples. In this baseline, one XGBoost model is trained for $dx_g$ and one XGBoost model is trained for $dy_g$.

\begin{figure}[t]
\centering

\includegraphics[width=0.7\columnwidth]{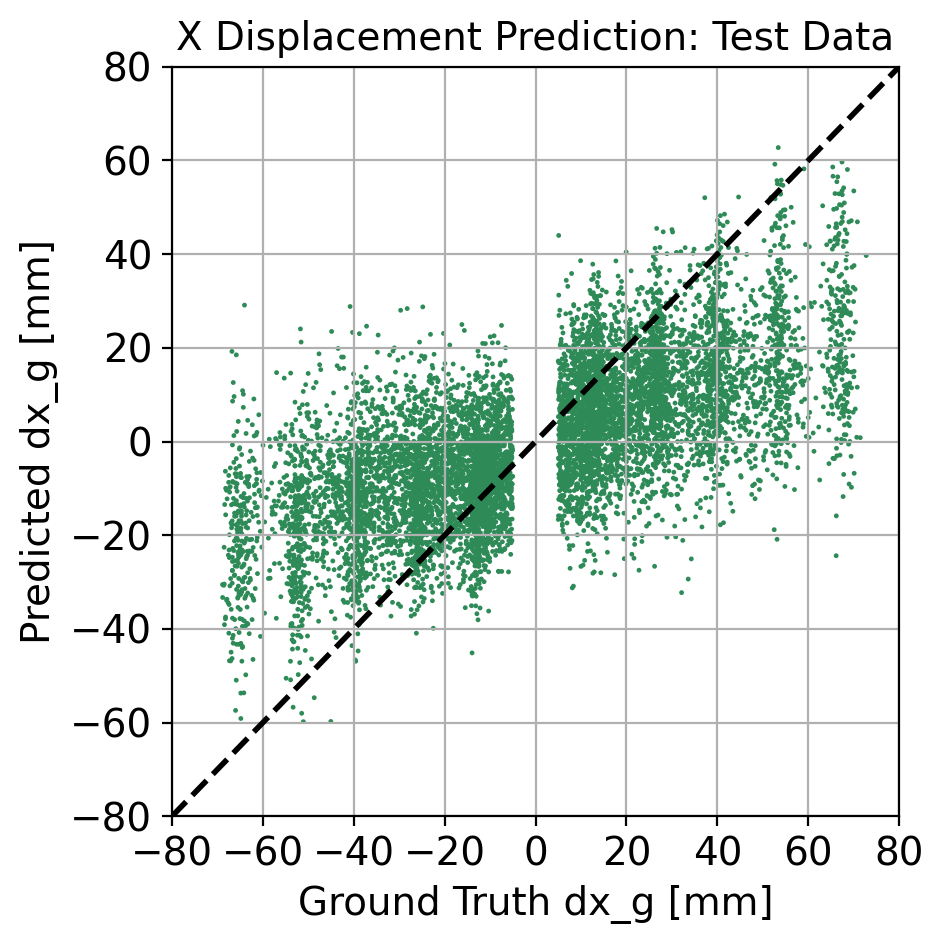}
\centerline{(a) Single-model $dx_g$ prediction}

\vspace{2mm}

\includegraphics[width=0.7\columnwidth]{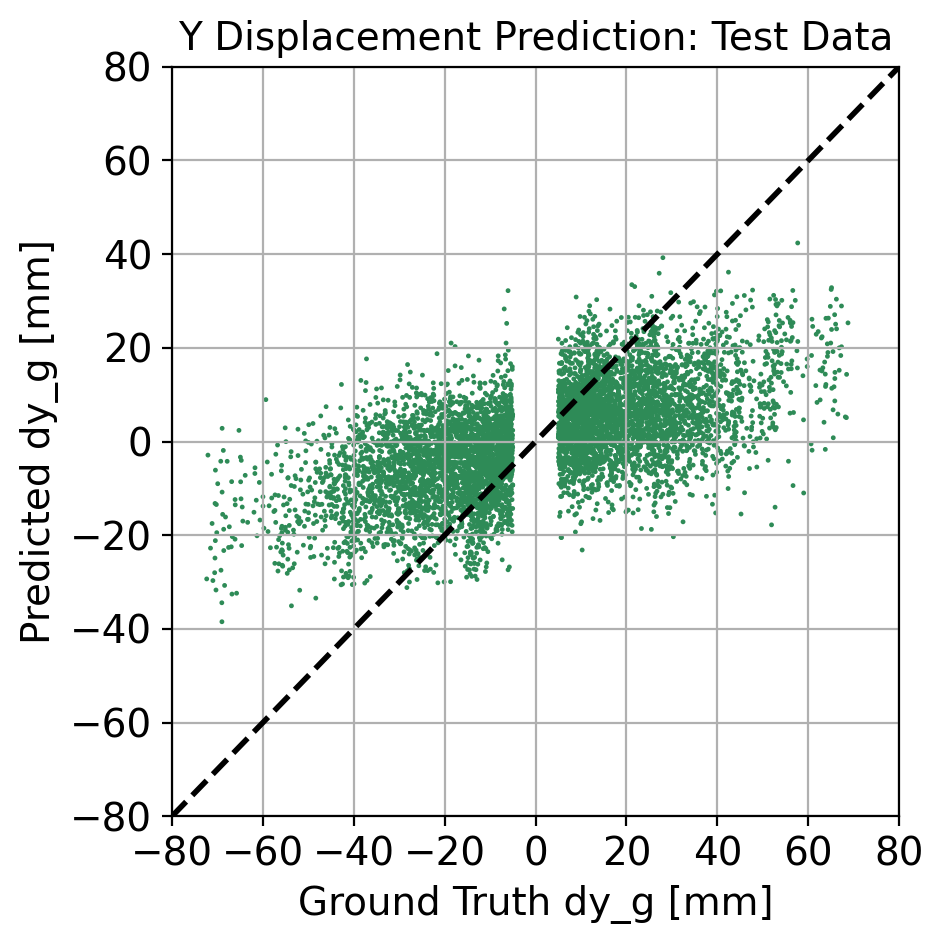}
\centerline{(b) Single-model $dy_g$ prediction}

\caption{Test displacement prediction results using single XGBoost models without motion-direction classification: (a) $dx_g$ prediction and (b) $dy_g$ prediction. The dashed line represents the ideal one-to-one relationship between predicted and ground-truth values.}
\label{fig:single_model_scatter}
\end{figure}

The test prediction results of the single-model baseline are shown in Fig.~\ref{fig:single_model_scatter}. The single $dx_g$ model exhibits a large spread around the ideal one-to-one dashed reference line, with a test displacement error standard deviation of 24.04 mm and a three-standard-deviation bound of 72.12 mm. Similarly, the single $dy_g$ model shows a noticeable spread around the ideal dashed reference line, with a test displacement error standard deviation of 20.83 mm and a three-standard-deviation bound of 62.49 mm.

\subsubsection{Longitudinal Displacement Prediction}
\begin{figure}[t]
\centering
\includegraphics[width=0.7\columnwidth]{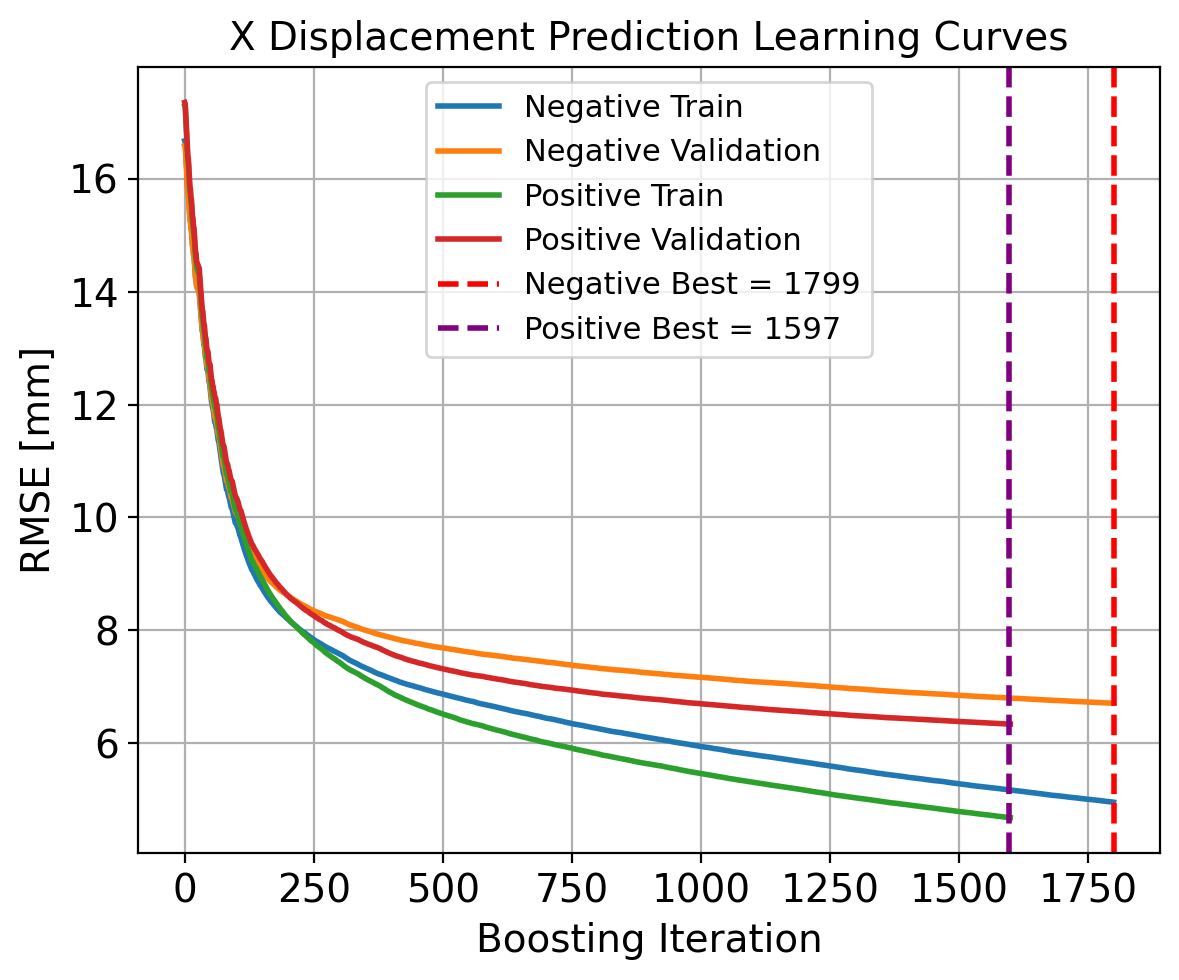}
\caption{Training and validation RMSE curves for the negative and positive $dx_g$ prediction models. The dashed vertical lines indicate the best boosting iterations selected by early stopping.}
\label{fig:dxg_learning_curves}
\end{figure}

\begin{figure}[t]
\centering
\includegraphics[width=0.7\columnwidth]{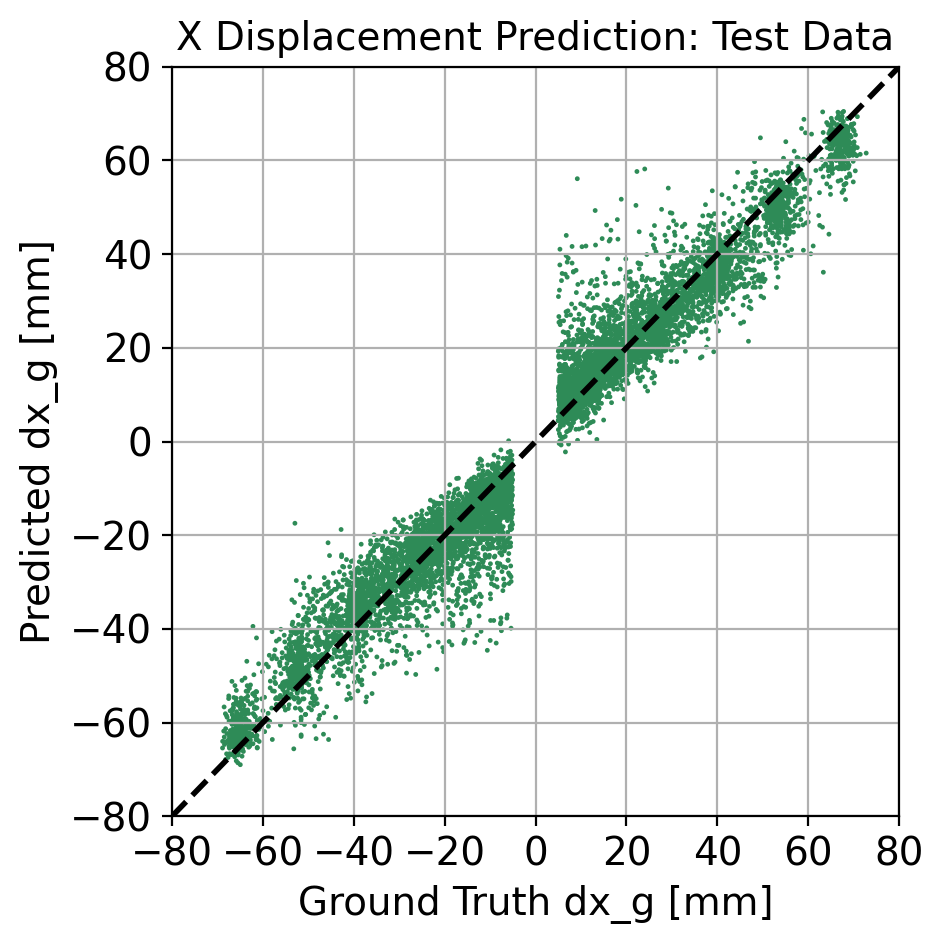}
\caption{Test longitudinal displacement prediction results. The dashed line represents the ideal one-to-one relationship between predicted and ground truth values.}
\label{fig:dxg_scatter}
\end{figure}

\begin{figure}[t]
\centering
\includegraphics[width=0.7\columnwidth]{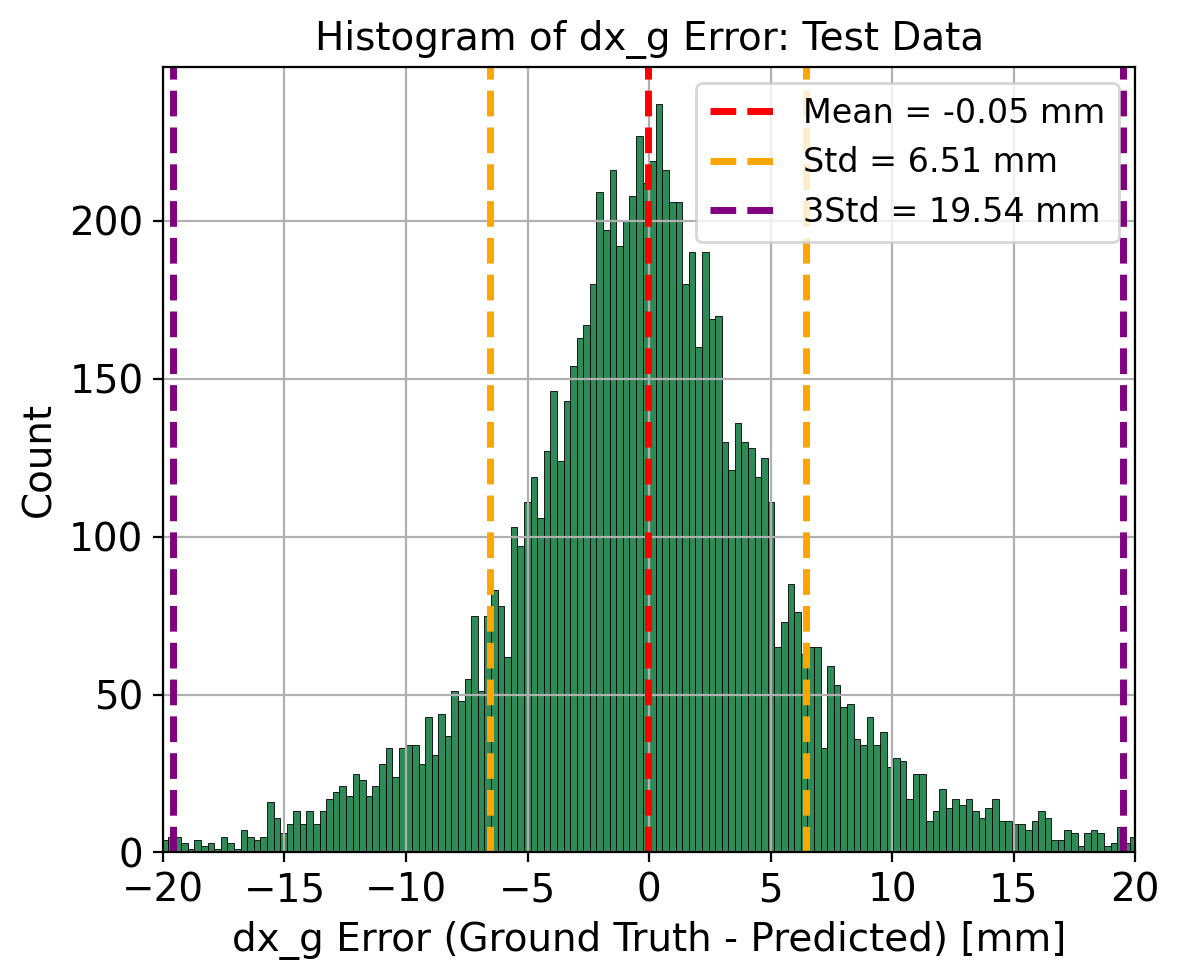}
\caption{Distribution of test longitudinal displacement errors for the positive and negative $dx_g$ models.}
\label{fig:dxg_error_histogram}
\end{figure}

The performance of the longitudinal displacement prediction framework is illustrated in Fig.~\ref{fig:dxg_learning_curves}, Fig.~\ref{fig:dxg_scatter}, and Fig.~\ref{fig:dxg_error_histogram}. Separate XGBoost predictors are trained for negative and positive $dx_g$ samples using the classifier output described in Section~\ref{subsec:classification_results}. The model hyperparameters are summarized in Table~\ref{tab:xgb_regressor_parameters}, and the corresponding validation and test metrics are reported in Table~\ref{tab:prediction_results}.

Fig. \ref{fig:dxg_learning_curves} shows that both longitudinal prediction models converge stably, with validation RMSE decreasing and then stabilizing as additional boosting iterations are added. The validation and test results in Table~\ref{tab:prediction_results} are reasonably consistent for both positive and negative $dx_g$ models, indicating good generalization. The positive displacement model achieves slightly lower prediction errors and higher $R^2$ values than the negative displacement model, but both models maintain reliable performance on unseen test data.

The test prediction results in Fig.~\ref{fig:dxg_scatter} show strong agreement between predicted and ground-truth longitudinal displacements. Most samples remain close to the ideal one-to-one dashed reference line across the displacement range, indicating that the direction-conditioned framework can estimate both positive and negative $dx_g$ values effectively.

The displacement error distribution in Fig.~\ref{fig:dxg_error_histogram} is centered near zero, indicating negligible systematic bias. The mean displacement error is -0.05 mm, and the standard deviation of the displacement error is 6.51 mm, resulting in a three-standard-deviation bound of 19.54 mm. Considering the vehicle length of approximately 225 mm, this bound corresponds to 8.68\% of the vehicle length.

Compared with the single $dx_g$ baseline in Fig.~\ref{fig:single_model_scatter}, which produced a test displacement error standard deviation of 24.04 mm and a three-standard-deviation bound of 72.12 mm, the proposed positive and negative $dx_g$ models reduced the three-standard-deviation bound to 19.54 mm. This corresponds to a reduction of approximately 72.9\%, demonstrating that separating longitudinal displacement directions substantially improves prediction accuracy.

\subsubsection{Lateral Displacement Prediction}

\begin{figure}[t]
\centering
\includegraphics[width=0.7\columnwidth]{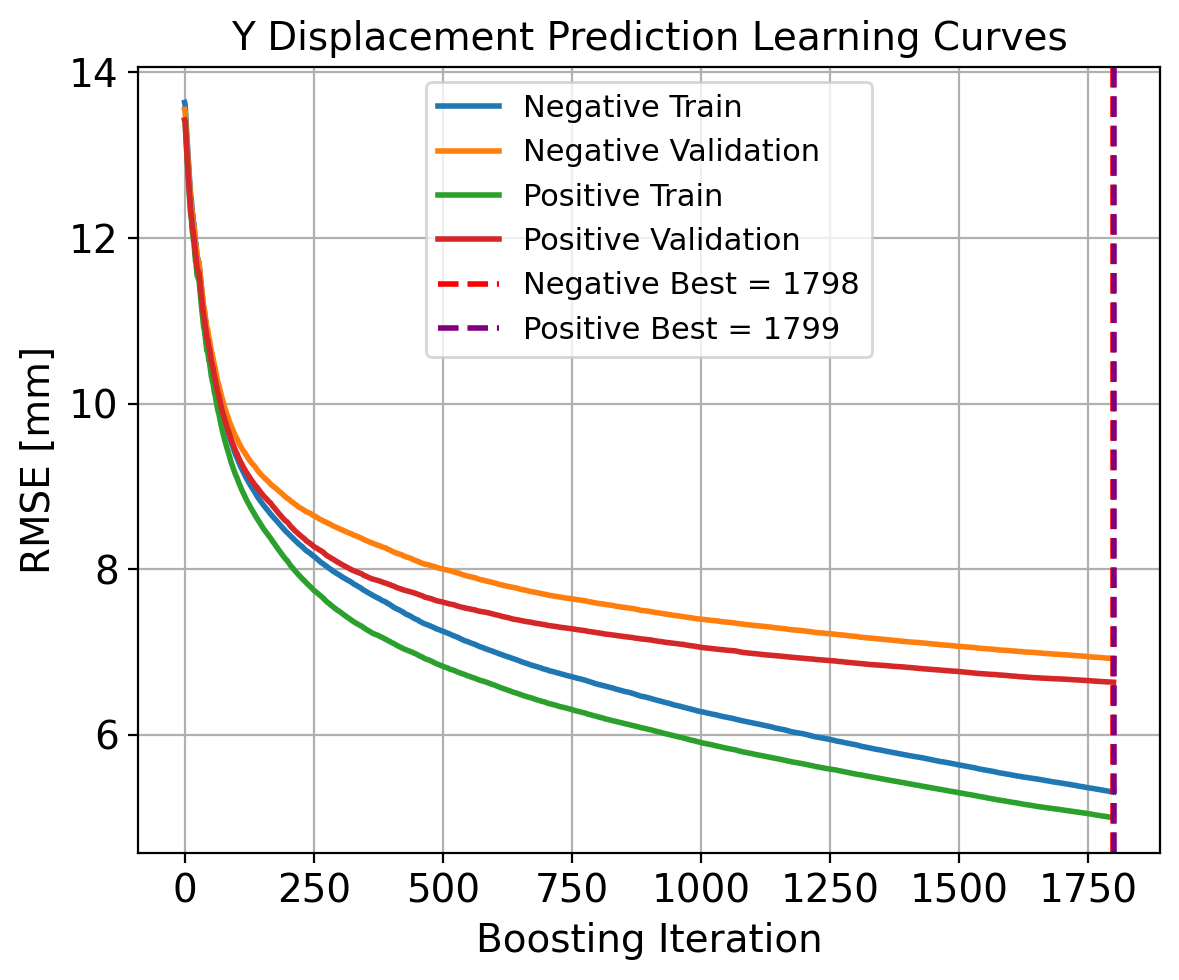}
\caption{Training and validation RMSE curves for the negative and positive $dy_g$ prediction models. The dashed vertical lines indicate the best boosting iterations selected by early stopping.}
\label{fig:dyg_learning_curves}
\end{figure}

\begin{figure}[t]
\centering
\includegraphics[width=0.7\columnwidth]{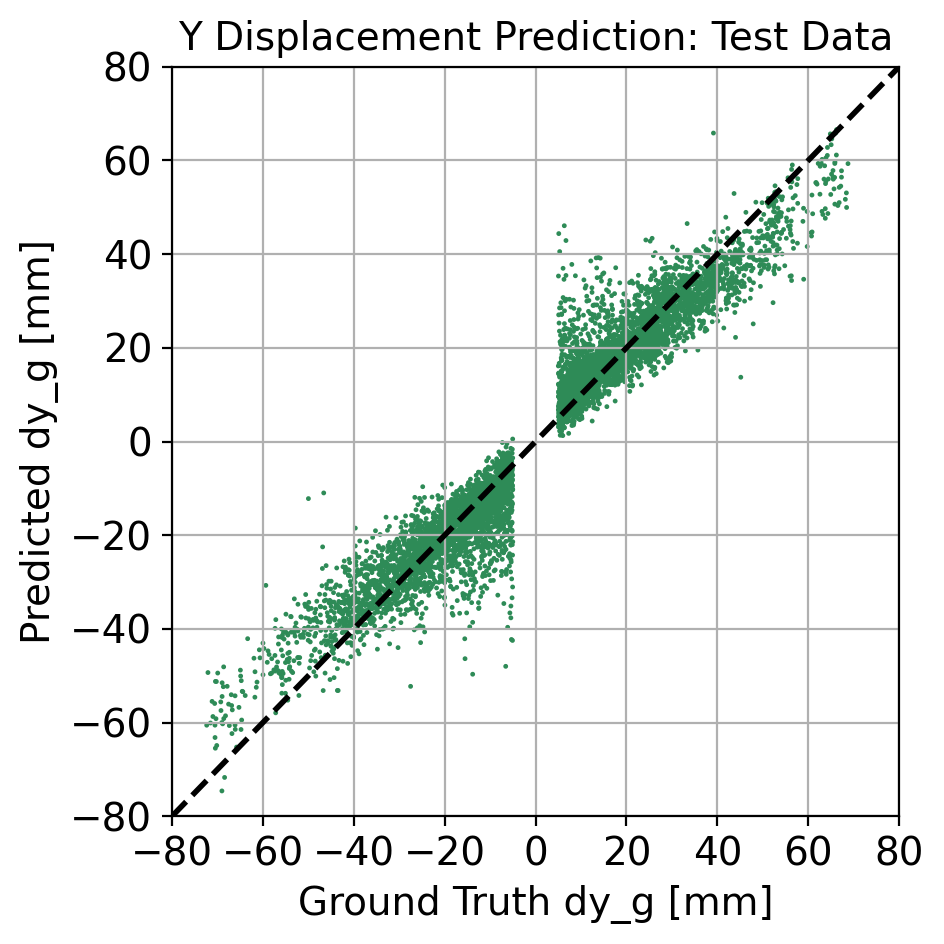}
\caption{Test lateral displacement prediction results. The dashed line represents the ideal one-to-one relationship between predicted and ground truth values.}
\label{fig:dyg_scatter}
\end{figure}

\begin{figure}[t]
\centering
\includegraphics[width=0.7\columnwidth]{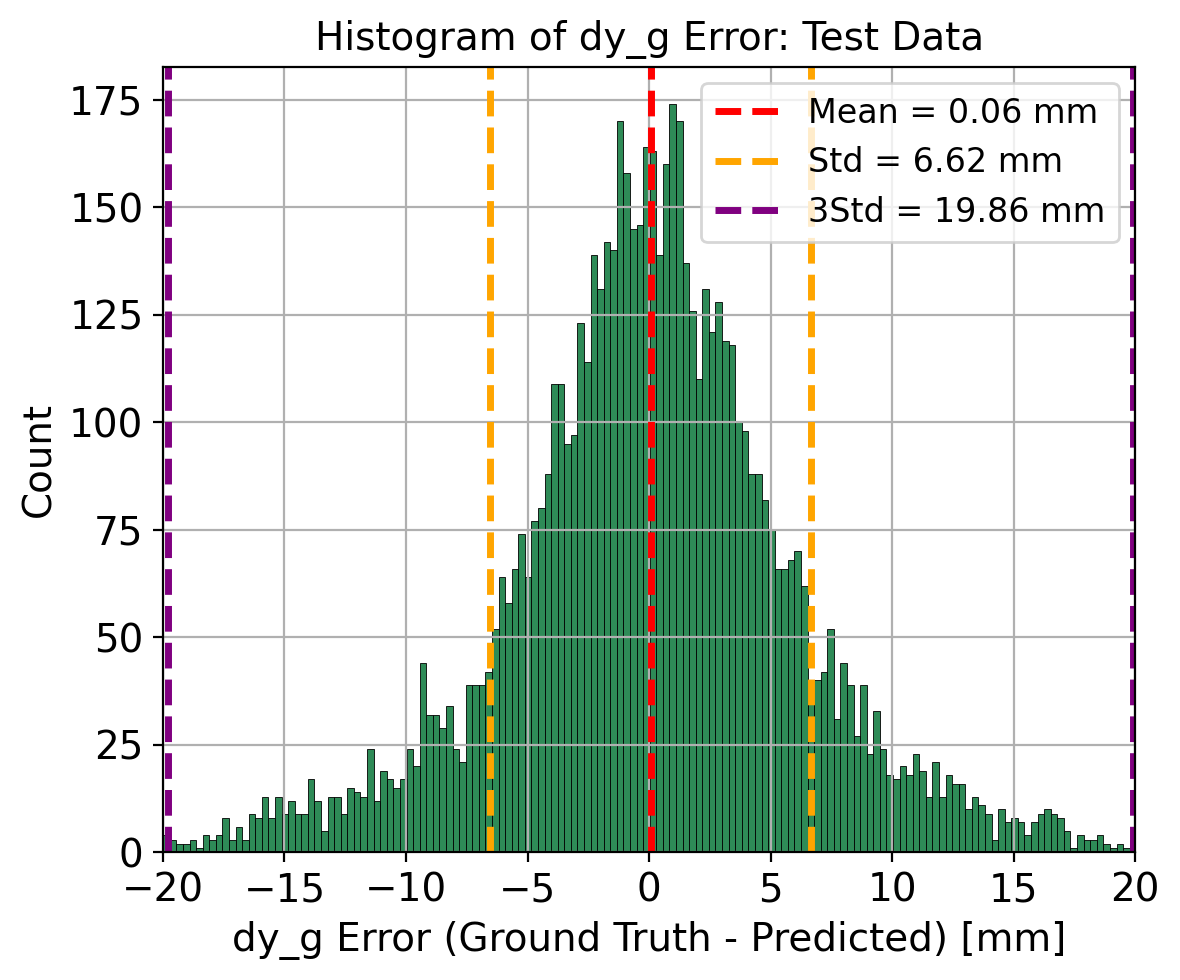}
\caption{Distribution of test lateral displacement errors for the positive and negative $dy_g$ models.}
\label{fig:dyg_error_histogram}
\end{figure}

The performance of the lateral displacement prediction framework is illustrated in Fig.~\ref{fig:dyg_learning_curves}, Fig.~\ref{fig:dyg_scatter}, and Fig.~\ref{fig:dyg_error_histogram}. Separate XGBoost predictors are trained for negative and positive $dy_g$ samples using the classifier output described in Section~\ref{subsec:classification_results}. The model hyperparameters are summarized in Table~\ref{tab:xgb_regressor_parameters}, and the corresponding validation and test metrics are reported in Table~\ref{tab:prediction_results}.

Fig. \ref{fig:dyg_learning_curves} shows stable convergence for both lateral prediction models, with validation RMSE decreasing and then stabilizing over the boosting iterations. The validation and test results in Table~\ref{tab:prediction_results} are reasonably consistent for both positive and negative $dy_g$ models, indicating consistent performance on unseen data. Compared with the $dx_g$ models, the lower $R^2$ values indicate that lateral displacement prediction remains more challenging.

The test prediction results in Fig.~\ref{fig:dyg_scatter} show that the predicted lateral displacements follow the ideal one-to-one dashed reference line across the displacement range. Although the spread around the reference line is larger than in the longitudinal case, most samples remain close to the ideal line, indicating that the direction-conditioned framework can estimate both positive and negative $dy_g$ values from stereo visual features.

The displacement error distribution in Fig.~\ref{fig:dyg_error_histogram} is centered near zero, indicating negligible systematic bias. The mean displacement error is 0.06 mm, and the standard deviation of the displacement error is 6.62 mm, corresponding to a three-standard-deviation bound of 19.86 mm. Considering the vehicle length of approximately 225 mm, this bound represents 8.83\% of the vehicle length.

Compared with the single $dy_g$ baseline in Fig.~\ref{fig:single_model_scatter}, which produced a test displacement error standard deviation of 20.83 mm and a three-standard-deviation bound of 62.49 mm, the proposed positive and negative $dy_g$ models reduced the three-standard-deviation bound to 19.86 mm. This corresponds to a reduction of approximately 68.2\%, confirming that separating lateral displacement directions improves prediction accuracy.

\subsection{Trajectory Reconstruction Evaluation}
\label{subsec:trajectory_reconstruction}

\begin{figure}
\centering
\includegraphics[width=0.7\linewidth]{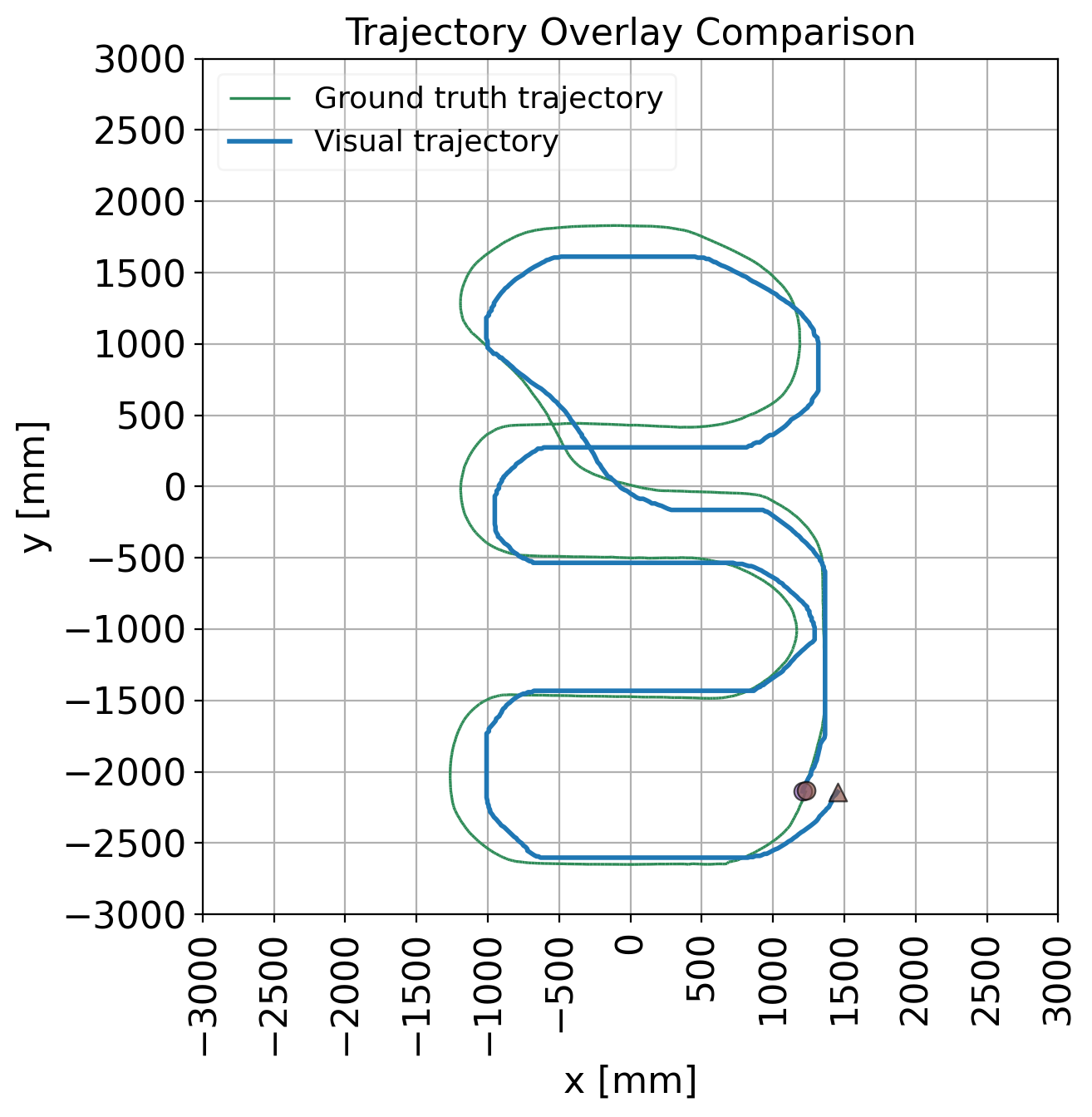}
\caption{Overlay comparison of the VICON ground-truth trajectory and the reconstructed visual trajectory. The green curve shows the ground-truth trajectory, and the blue curve shows the trajectory reconstructed from the proposed visual displacement predictor.}
\label{fig:trajectory_overlay_comparison}
\end{figure}

The predicted planar displacement increments are recursively accumulated relative to the starting point to evaluate trajectory-level performance. Fig.~\ref{fig:trajectory_overlay_comparison} shows the VICON ground-truth trajectory and the trajectory reconstructed from the proposed visual displacement predictor. The green curve represents the ground-truth trajectory, and the blue curve represents the reconstructed visual trajectory. The trajectory is reconstructed using samples from the same overall dataset used for model development.

As shown in Table~\ref{tab:trajectory_reconstruction_comparison}, the proposed visual predictor achieved an ATE RMSE of 210.92 mm and a translational RPE RMSE of 7.12 mm. The Kabsch+RANSAC baseline produced larger errors, with an ATE RMSE of 899.40 mm and a translational RPE RMSE of 38.77 mm. Since both methods use the same SIFT correspondences, KLT tracking, and available quadruples, the lower trajectory error of the proposed method demonstrates the benefit of the 101-dimensional geometric feature construction and the conditional classification-prediction framework.

\begin{table}
\centering
\caption{Trajectory reconstruction performance comparison.}
\label{tab:trajectory_reconstruction_comparison}
\begin{tabular}{lcc}
\hline
Method & ATE RMSE [mm] & RPE RMSE [mm] \\
\hline
Visual predictor & \textbf{210.92} & \textbf{7.12} \\
KABSCH+RANSAC & 899.40 & 38.77 \\
\hline
\end{tabular}
\end{table}

To further evaluate the trajectory-level performance of the proposed framework, six recent visual odometry and SLAM methods were implemented and evaluated using the collected image sequences. The comparison includes MAC-VO~\cite{Qiu2025MACVO}, DROID-VO and DROID-SLAM~\cite{teed2021droidslam}, TartanVO~\cite{wang2021tartanvo}, DPVO~\cite{teed2023dpvo}, and ORB-SLAM3~\cite{campos2021orbslam3}, as summarized in Table~\ref{tab:vo_slam_trajectory_comparison}. Five runs are considered for each method, and full-trajectory results are reported for methods that successfully reconstructed the complete sequence. The results show that the proposed visual predictor achieved the lowest ATE RMSE and translational RPE RMSE among the methods evaluated over complete trajectories.

ORB-SLAM3~\cite{campos2021orbslam3} produced fragmented trajectories and did not maintain continuous tracking throughout the complete sequence; therefore, its reported errors correspond only to the successfully tracked portions. DPVO~\cite{teed2023dpvo} also exhibited variable trajectory coverage across the five runs. Since DPVO~\cite{teed2023dpvo} and TartanVO~\cite{wang2021tartanvo} operate using monocular input, trajectory alignment was required for metric evaluation. Overall, the comparison shows that several VO and SLAM methods maintained relatively low frame-to-frame RPE while accumulating larger global trajectory errors, whereas the proposed framework maintained both low relative displacement error and substantially lower accumulated trajectory error over the complete trajectory.


\begin{table*}
\centering
\caption{Trajectory-level performance comparison with recent visual odometry and SLAM methods. Results are reported as mean $\pm$ standard deviation over five runs.}
\label{tab:vo_slam_trajectory_comparison}
\begin{tabular}{lcccc}
\hline
Method & Input & Coverage [\%] & ATE RMSE [mm] & RPE RMSE [mm] \\
\hline
\textbf{Proposed visual predictor} & \textbf{Stereo} & $\mathbf{100.00\pm0.00}$ & $\mathbf{210.92\pm0.00}$ & $\mathbf{7.12\pm0.00}$ \\
MAC-VO~\cite{Qiu2025MACVO} & Stereo & $100.00\pm0.00$ & $3406.71\pm12.65$ & $72.08\pm0.10$ \\
DROID-VO~\cite{teed2021droidslam} & Stereo & $100.00\pm0.00$ & $1886.96\pm14.59$ & $9.30\pm0.01$ \\
DROID-SLAM~\cite{teed2021droidslam} & Stereo & $100.00\pm0.00$ & $1921.85\pm10.23$ & $11.68\pm0.28$ \\
TartanVO~\cite{wang2021tartanvo} & Monocular & $100.00\pm0.00$ & $999.93\pm0.00$ & $9.91\pm0.00$ \\
DPVO~\cite{teed2023dpvo} & Monocular & $83.12\pm23.99$ & $1191.76\pm267.21$ & $85.09\pm19.00$ \\
ORB-SLAM3~\cite{campos2021orbslam3} & Stereo & $19.54\pm8.98$ & $842.78\pm846.38$ & $33.19\pm6.04$ \\
\hline
\end{tabular}
\end{table*}

\subsection{Discussion}\label{subsec:discussion}
The experimental results demonstrate that the proposed framework can predict short-horizon planar global displacement using compact geometric feature representations. By separating motion directions before displacement prediction, the conditional structure allows the XGBoost models to learn specialized mappings from stereo temporal features to planar global displacement components. The results also show that meaningful displacement information can be extracted from a small number of stereo temporal quadruples using the engineered features described in Section~\ref{subsec:feature_construction}, supporting the effectiveness of compact and geometrically interpretable representations for visual displacement prediction.

The use of different hyperparameter settings for the $dx_g$ and $dy_g$ classifiers and the four sign-conditioned predictors reflects the different motion characteristics of the longitudinal and lateral displacement components. The classification and prediction results show that $dy_g$ remains slightly more challenging than $dx_g$, with lower prediction $R^2$ values and a slightly larger displacement error spread. Therefore, the $dx_g$ and $dy_g$ classifiers and the positive and negative displacement predictors are tuned separately. The hyperparameter settings reported in the corresponding tables represent the best validation-based configurations obtained for each classifier and predictor.


Computational performance was evaluated on a Linux workstation with a 12-core, 24-thread x86\_64 processor, 125.5 GB of RAM, and four NVIDIA Quadro RTX 6000 GPUs with 24 GB each. The framework was executed on the CPU, and the GPUs were not used for timing. As summarized in Table~\ref{tab:computational_timing}, generation of the 101 features required $214.8 \pm 5.8$ ms, while directional classification and conditional regression required 0.8--0.9 ms and 0.8--1.1 ms, respectively. Thus, computational cost is dominated by visual feature generation, with minimal additional XGBoost inference latency. The reported feature-generation time corresponds to CPU-only processing; no GPU acceleration was used for SIFT, KLT tracking, stereo correspondence, or geometric feature construction. The complete framework requires approximately 217 ms per displacement estimate, corresponding to 4.6 updates per second. The 20 Hz image acquisition and displacement update rates represent different system stages and need not be equal. Given the measured mean vehicle speed of approximately 0.15 m/s, the 4.6 Hz update rate corresponds to a displacement update approximately every 32.6 mm of vehicle travel, which is about 14.5\% of the 225 mm vehicle length. This provides sufficient temporal resolution for the evaluated vehicle motion and experimental environment.

\begin{table}[t]
\centering
\caption{Computational Timing of the Proposed Framework}
\label{tab:computational_timing}
\begin{tabularx}{\columnwidth}{X >{\centering\arraybackslash}p{0.28\columnwidth}}
\hline
\textbf{Processing Stage} & \textbf{Time [ms]} \\
\hline
101-feature generation       & $214.8 \pm 5.8$ \\
Directional classification  & $0.8$--$0.9$ \\
Conditional regression      & $0.8$--$1.1$ \\
\hline
\textbf{Total}               & $\mathbf{\approx 216.8}$ \\
\hline
\end{tabularx}
\end{table}

Although the experiments are conducted in a miniature city environment, the proposed framework is methodologically scalable to real vehicle applications. The algorithmic stages, including stereo feature correspondence, temporal feature tracking, geometric feature construction, and planar global displacement prediction, are not specific to the physical size of the experimental platform. In real vehicles, the stereo baseline, camera intrinsics, and mounting configuration can be selected according to the desired operating range of feature distances from the camera. This allows the system to focus on visual features that provide reliable stereo disparity and temporal motion information while avoiding features that are either too close or too far to provide stable displacement cues.

In this study, VICON is used only to provide accurate ground-truth displacement targets during indoor data collection. During inference, the proposed framework predicts planar global displacement directly from stereo image measurements and does not require VICON measurements. Therefore, the experimental setup serves as a validation environment for developing and evaluating the proposed visual displacement prediction framework, while future work can extend the same methodology to larger scale outdoor data collection and visual-inertial navigation.

\section{Conclusion and Future Work}\label{sec:conclusion}

This paper presents a stereo visual navigation framework for short-horizon planar global displacement prediction under GNSS-compromised or GNSS-denied conditions. The framework combines SIFT stereo correspondence, chained KLT tracking, compact geometric features, motion direction classification, and conditional XGBoost displacement prediction. Ten stereo-temporal quadruples produce 101 geometric features for predicting $dx_g$ and $dy_g$.

Experimental evaluation is conducted using a custom differential-drive vehicle operating in an indoor miniature city environment instrumented with a millimeter-level accurate VICON motion capture system. The proposed sign classifiers achieved test accuracies of 88.50\% and 88.00\% for $dx_g$ and $dy_g$, respectively. The displacement prediction error distributions produced three-standard-deviation bounds of 19.54 mm for $dx_g$ and 19.86 mm for $dy_g$, corresponding to 8.68\% and 8.83\% of the 225 mm vehicle length. At the trajectory level, the reconstructed visual trajectory achieved an ATE RMSE of 210.92 mm and a translational RPE RMSE of 7.12 mm.

Compared with six recent visual odometry and SLAM methods, the proposed framework achieved the lowest ATE and translational RPE among the methods that reconstructed complete trajectories. Computational evaluation further showed a total processing time of approximately 216.8 ms per displacement estimate, corresponding to 4.6 updates per second, or one displacement update every 32.6 mm of vehicle travel, equivalent to about 14.5\% of the 225 mm vehicle length.

These results demonstrate that accurate short-horizon planar displacement prediction can be achieved using compact stereo geometric features and lightweight machine learning models.

Future work will focus on two extensions. First, the proposed stereo visual displacement prediction framework will be integrated with IMU measurements to develop a visual-inertial navigation system (VINS) for improved localization continuity in GNSS-compromised and GNSS-denied environments. Second, an object detection stage such as You Only Look Once (YOLO) will be added to identify stationary regions in image frames before stereo temporal matching, reducing the influence of features detected on dynamic or moving objects.

\section*{Acknowledgments}
This research is supported by the University Transportation Center (UTC), U.S. Department of Transportation, under Grant 69A3552348327. This work is also partially supported by NASA-ULI under Cooperative Agreement Number 80NSSC25M7098, by the National Science Foundation (NSF) under Grant 2301553, and by NC-DOT AAM and UAS under Grant RP2025-43.

\bibliographystyle{IEEEtran}
\bibliography{ref}

\vfill

\end{document}